\PassOptionsToPackage{hyperfootnotes=false}{hyperref}
\documentclass[a4paper,fleqn]{cas-sc}
\usepackage[numbers,sort&compress]{natbib}
\usepackage{longtable}
\usepackage{float}
\usepackage{overpic}
\usepackage{subcaption}
\usepackage{placeins}
\usepackage{xurl}

\ExplSyntaxOn
\keys_set:nn { stm / mktitle } { nologo = true }
\ExplSyntaxOff

\begin{document}
\shorttitle{WSP of Reusable Neural Representations for HAR}
\shortauthors{G. Civitarese}
\title[mode=title]{Weight-Space Programming of Reusable Neural Representations for Human Activity Recognition}
\author[1]{Gabriele Civitarese}[orcid=0000-0002-8247-2524]
\cormark[1]
\ead{gabriele.civitarese@unimi.it}
\affiliation[1]{organization={Department of Computer Science, University of Milan},
  addressline={Via Celoria 18},
  city={Milan},
  postcode={20133},
  country={Italy}}
\cortext[1]{Corresponding author}

\begin{abstract}
Self-supervised learning and sensor foundation models mitigate label scarcity in sensor-based Human Activity Recognition (HAR) by learning representations from unlabeled sensor datasets. Recently, \emph{Weight-Space Programming} (WSP) emerged as an alternative to construct neural networks by translating domain knowledge into numerical weights through a large language model (LLM).

In this paper, we investigate whether LLMs can program neural HAR encoders using domain knowledge about inertial sensing and movement. We conduct an investigation across seven neural architectures, six wearable HAR datasets, and five labeled training budgets, evaluating linear probing, nonlinear probing with frozen encoders, and end-to-end fine-tuning. We compare with random initialization, LLM-assisted handcrafted features, self-supervised encoders, and sensor foundation models. With the full validation partition, six of seven programmed encoders outperform matched random initialization under nonlinear probing on each dataset.
In an exploratory case study of iSPLInception, with ten labeled training windows per class, WSP improves nonlinear-probe macro-F1 by 26.89 percentage points over random initialization and by 4.21 points over architecture-matched self-supervised pre-training. 
The programmed encoder also provides an advantageous initialization for fine-tuning under limited labeled training data, despite exhibiting weaker linear accessibility than its self-supervised counterpart. Controlled weight permutation experiments show that the downstream utility of the evaluated programmed encoders depends on the organization of their numerical parameters. These findings demonstrate the feasibility of constructing reusable neural representations without sensor-data pre-training.
\end{abstract}


\maketitle

\textcolor{red}{\textbf{This manuscript has been submitted for peer review.}}

\section{Introduction}\label{sec:intro}

Sensor-based Human Activity Recognition (HAR) is a fundamental problem in ubiquitous and wearable computing, supporting applications ranging from healthcare and well-being to sports~\cite{haresamudram2025past}. Despite decades of research, labeled data scarcity remains a major challenge, particularly in real-world settings where annotation is prohibitive.  For this reason, a central problem is not merely learning classifiers from limited labeled examples, but starting from informative representations enabling few-shot downstream learning.

Traditionally, handcrafted features have encoded domain knowledge into mathematical descriptors~\cite{anguita2013public}, while deep learning models learn representations directly from data~\cite{wang2019deep}. Self-supervised learning mitigates label scarcity by decoupling representation learning from downstream supervision~\cite{yuan2024ssl}. This paradigm motivated sensor foundation models that provide reusable representations across sensing configurations, datasets, and tasks~\cite{luo2026normwear,ye2026imudino}. However, self-supervised pre-training still requires large unlabeled datasets to optimize neural network parameters through backpropagation. This raises a fundamental question: \textit{is sensor data necessary to construct useful neural representations, or can existing knowledge about sensing and human movement be directly instantiated in neural weights?}

Recent advances in Large Language Models (LLMs) offer an opportunity to investigate this question through \emph{Weight-Space Programming} (WSP), an emerging paradigm in which frontier LLMs directly construct neural network parameters to implement desired computations without conventional gradient-based optimization~\cite{takehi2026sparks}. Unlike approaches where LLMs generate architectures, learning objectives, or training code, WSP directly specifies the numerical parameters governing neural computations. Initial demonstrations of WSP effectiveness include constructing game-playing networks, repairing physical control policies, and modifying the behavior of pretrained language models~\cite{takehi2026sparks}.

HAR is a compelling setting for WSP because decades of research have established substantial knowledge about how human movement manifests in sensor signals, including temporal dependencies, periodicity, variability, frequency content, and coordination across sensing axes and modalities~\cite{bulling2014tutorial,haresamudram2021cpc}.
LLMs could translate this knowledge into weights implementing meaningful signal-processing computations rather than requiring networks to discover such properties from data.

A natural application of WSP to HAR would be to program the weights of a classifier to recognize a predefined set of activities.
However, preliminary experiments across different classifier configurations indicated that programmed decision rules could distinguish broad movement patterns but struggled to capture finer distinctions between individual activities. These observations suggest that prior knowledge about human movement may be more readily exploited to construct informative signal representations than to determine how such information should be combined to discriminate specific activities.

In this paper, we therefore investigate a representation-centric application of WSP, in which LLMs construct neural encoders that transform inertial signals into reusable embeddings, leaving task-specific discrimination to data-driven adaptation. 
By decoupling representation construction from classification, similarly to the self-supervised paradigm, this formulation avoids committing programmed weights to a specific activity vocabulary and enables us to assess their representational utility independently of task-specific encoder optimization.
Our approach bridges handcrafted feature engineering and deep representation learning: the LLM agent translates domain knowledge directly into the parameter space of a neural encoder without sensor data. 
Sensor data are subsequently used for supervised adaptation using labeled training windows.

Our goal is to investigate the feasibility of direct weight construction as an alternative mechanism for obtaining neural representations of human movement, characterizing its effectiveness and complementarity with established representation learning approaches. We compare programmed encoders with their randomly initialized counterparts to isolate the contribution of LLM-generated weights, and with handcrafted features, self-supervised encoders, and sensor foundation models to contextualize their utility.

Our experimental investigation spans seven neural architectures, six wearable HAR datasets, and five labeled training budgets under three adaptation regimes: linear and nonlinear probing with frozen encoders, and end-to-end fine-tuning.
Our findings demonstrate that directly programmed weights can outperform conventional random initialization both as frozen feature extractors and as starting points for supervised learning, with particularly pronounced benefits under limited labeled training data. The analysis of iSPLInception further reveals that effective nonlinear discrimination and coherent activity neighborhoods can coexist with weaker linear accessibility than in its self-supervised counterpart.

Overall, our contributions are threefold: 

\begin{itemize}
    \item We introduce representation-centric Weight-Space Programming for HAR, enabling the direct construction of reusable neural encoders by translating domain knowledge into neural parameters without sensor-data pre-training.
    \item We conduct a systematic experimental investigation across seven neural architectures, six wearable HAR datasets, five labeled training budgets, and three downstream adaptation regimes, assessing programmed weights as both frozen feature extractors and initializations for supervised learning.
    \item We investigate the functional and representational properties of programmed encoders through controlled weight perturbations, embedding-space analyses, and comparisons of linear and nonlinear accessibility, providing insights into how directly programmed knowledge supports downstream learning.
\end{itemize}

\section{Related Work}\label{sec:related}

\subsection{Representation Learning for Sensor-Based HAR}

Traditional HAR approaches rely on handcrafted representations that encode statistical, temporal, and frequency-domain properties of sensor signals~\cite{bulling2014tutorial,haresamudram2019features,haresamudram2025past}. Although deep learning has progressively reduced the need for explicit feature engineering~\cite{wang2019deep,zhang2022deep}, the design of neural architectures remains strongly influenced by domain knowledge. Prominent examples include convolutional and recurrent architectures for capturing local signal patterns and temporal dependencies~\cite{ordonez2016deep}, inception-based architectures for multi-scale feature extraction~\cite{ispInception}, and attention-based architectures for modeling temporal and cross-sensor relationships~\cite{hart2023}.

Handcrafted inertial features remain competitive with deep models trained on raw signals in several HAR benchmarks~\cite{feng2026sensorlayouts,yao2026featureanchors}. Hybrid models can also learn to use explicit descriptors. For example, rTsfNet learns multiple rotations of the IMU signals and applies time-series feature extraction to the rotated signals~\cite{enokibori2024rtsfnet}. Recently, Yao et al.~\cite{yao2026featureanchors} found that several handcrafted feature families were weakly recoverable by linear probes of frozen, task-trained TimesNet embeddings, even when the classifier performed well.

To mitigate label scarcity, several works have investigated self-supervised learning (SSL) for wearable HAR. Existing approaches span multi-task learning~\cite{saeed2019multitask}, masked signal reconstruction~\cite{haresamudram2020masked}, contrastive learning~\cite{tang2020exploring}, contrastive predictive coding~\cite{haresamudram2021cpc}, masked convolutional autoencoders~\cite{maskcae2024}, and discrete latent representations~\cite{haresamudram2024discrete}. Systematic investigations have characterized the effectiveness of SSL across sensing configurations, datasets, and downstream learning scenarios~\cite{haresamudram2022assessing}, as well as its dependence on the amount of unlabeled pre-training data~\cite{dhekane2023much}. Ek et al.~\cite{ek2025comparing} compared contrastive, generative, and predictive SSL approaches across convolutional and transformer-based architectures, highlighting the effectiveness of masked autoencoders (MAE) under label scarcity.

More recently, large-scale pre-training has enabled the development of reusable sensor encoders~\cite{bian2026foundation}. Yuan et al.~\cite{yuan2024ssl} leveraged approximately 700,000 person-days of accelerometer data to learn transferable representations for HAR. Other works have pursued broader foundation models for heterogeneous sensing modalities and downstream applications, including NormWear~\cite{luo2026normwear}, alongside models specifically targeting inertial sensing, such as IMUDINO~\cite{ye2026imudino}. While these approaches reduce the dependence on labeled data, they still rely on large unlabeled sensor datasets for representation construction. Our work investigates whether useful neural representations can instead be constructed directly from existing domain knowledge.

\subsection{Large Language Models for Sensor-Based HAR}

Recent research has investigated LLMs as a source of knowledge about human activities and their manifestations in sensor data~\cite{bian2026foundation}. A prominent research direction concerns zero-shot activity recognition, where LLMs directly reason over sensor observations without task-specific training. HARGPT~\cite{ji2024hargpt} investigates the ability of LLMs to recognize activities from raw inertial measurements through prompting, while ADL-LLM~\cite{civitarese2025zeroshot} transforms ambient sensor events into textual representations to recognize activities of daily living in smart homes. Other approaches exploit LLMs as external knowledge providers for conventional HAR models. For instance, ContextGPT~\cite{arrotta2024contextgpt} retrieves common-sense knowledge about the relationships between activities and contextual information, incorporating it into neuro-symbolic classifiers to mitigate label scarcity.

A complementary research direction bridges the gap between numerical sensor signals and language representations through multimodal learning. IMU2CLIP~\cite{moon2023imu2clip} aligns inertial measurements with textual and visual representations, enabling language-grounded motion understanding. SensorLLM~\cite{li2025sensorllm} aligns sensor measurements with textual descriptions of signal trends and subsequently adapts the LLM to activity classification, while LLM4HAR~\cite{hong2025llm4har} integrates sensor embeddings into pretrained language models to improve cross-domain generalization. LanHAR~\cite{yan2025lanhar} leverages LLM-generated semantic interpretations of sensor observations and activity labels to address cross-dataset heterogeneity. More recently, SensorLM~\cite{zhang2025sensorlm} exploits large-scale sensor-language pre-training to support zero-shot recognition, few-shot learning, and cross-modal retrieval.

These works demonstrate the potential of linguistic and common-sense knowledge to complement conventional sensor-based learning. Our approach investigates a fundamentally different mechanism for transferring such knowledge into HAR models: rather than using LLMs to interpret sensor observations, provide semantic supervision, or facilitate sensor-language alignment, we use them to directly construct the numerical parameters of neural encoders. Once programmed, these encoders operate on sensor signals independently of the LLM, without requiring language representations or LLM-based reasoning during downstream inference.

\subsection{Weight-Space Programming}

The idea of explicitly constructing neural computations rather than learning them from data anticipates WSP by a decade. Scattering networks~\cite{bruna2013invariant} construct multilayer signal representations using analytically defined filters, while Tracr~\cite{lindner2023tracr} compiles formally specified algorithms directly into transformer weights. WSP extends this possibility by leveraging the ability of LLMs to devise computational strategies and implement them directly in neural network parameters.

Takehi et al.~\cite{takehi2026sparks} provided initial evidence of WSP across several domains, including the construction of game-playing networks, the repair of physical control policies, and targeted modifications of pretrained language models. Subsequent studies have investigated the reproducibility of these findings~\cite{goworek2026replicating} and introduced benchmarks for systematically assessing WSP capabilities. WeightBench~\cite{marasini2026weightbench} evaluates LLMs across tasks including weight interpretation, network repair, and the construction of neural networks implementing predefined behaviors, while OpenWSP~\cite{moreira2026openwsp} focuses on weight interpretation, behavioral modification, and skill acquisition in pretrained language models. Ok and Lee~\cite{ok2026wsp} further investigated architectures specifically designed for weight programmability, suggesting that architectures effective under gradient-based learning are not necessarily optimal for direct weight construction.

Recent applications have expanded the scope of WSP beyond algorithmic tasks. WeightCode~\cite{li2026weightcode} investigates the installation of new capabilities into existing networks, with applications in embodied navigation, compositional command understanding, and visual recognition. Lindholz et al.~\cite{lindholz2026medical} explored whether LLMs can translate medical knowledge into functional image classifiers without access to imaging data, demonstrating promising zero-shot performance but also clear limitations compared with supervised learning. Zenkner et al.~\cite{zenkner2026coretab} extended WSP to tabular classification, demonstrating the effectiveness of directly programmed sparse neural networks and revealing that subsequent gradient-based optimization can degrade their predictive performance. Mehta et al.~\cite{mehta2026interpretable} explored WSP for constructing interpretable neural computations, including arithmetic, sentiment classification, and brain encoding. Particularly relevant to our work, their brain encoding experiments combine programmed feature representations with learned regression readouts, demonstrating the applicability of WSP to intermediate representation construction.
Varam et al.~\cite{varam2026mixedsignals} programmed task-specific EEG classifiers from scratch using recordings from five practice subjects and iterative feedback.

Our work extends the representation-centric use of WSP to sensor-based HAR, investigating whether neural encoders constructed without sensor observations can be reused across datasets with distinct activity vocabularies. We systematically investigate their utility as frozen feature extractors and neural network initializations, their dependence on the target architecture, and their effectiveness relative to established knowledge-driven and data-driven representation construction approaches.

\section{Representation-Centric Weight-Space Programming}
\label{sec:method}

\subsection{Overview and Problem Formulation}
\label{sec:formulation}

The proposed approach aims to construct neural HAR encoders by
translating knowledge about inertial sensing and human movement
directly into neural network parameters. Unlike conventional
representation learning, where the encoder parameters emerge
from optimization over sensor observations, our approach relies
on an LLM to determine which signal properties should be
captured, devise computational strategies to extract them,
and implement these strategies through numerical weights.

Let $\mathbf{x}\in\mathbb{R}^{T\times C}$ denote a window
of inertial sensor measurements, where $T$ is the number of
temporal samples and $C$ is the number of sensing channels.
We consider a neural encoder $f_{\boldsymbol{\theta}}$ that
maps each sensor window into a fixed-dimensional embedding:

\begin{equation}
    \mathbf{z} =
    f_{\boldsymbol{\theta}}(\mathbf{x}),
    \qquad
    \mathbf{z}\in\mathbb{R}^{D},
\end{equation}

where $\boldsymbol{\theta}$ denotes the encoder parameters
and $D$ is the embedding dimensionality.

In self-supervised representation learning,
$\boldsymbol{\theta}$ is obtained by optimizing a learning
objective over unlabeled sensor observations. In WSP, the encoder parameters are instead constructed through an
LLM-driven programming process:

\begin{equation}
    \boldsymbol{\theta}_{\mathrm{WSP}} =
    \mathcal{P}_{\mathrm{LLM}}
    (\mathcal{A},\mathcal{S},\mathcal{O}),
    \label{eq:wsp}
\end{equation}

where $\mathcal{A}$ denotes the neural architecture,
$\mathcal{S}$ specifies the sensing characteristics, and
$\mathcal{O}$ describes the representation objective.
$\mathcal{P}_{\mathrm{LLM}}$ represents the overall
weight-programming process, including the formulation
of a computational strategy and its numerical implementation.

The sensing specification provides the information necessary
to reason about the physical meaning and temporal organization
of the input signals, whereas the representation objective
describes the desired functionality of the encoder without
prescribing the individual features or computations to
implement.

A central requirement of our approach is that the programmed
encoder should not be constructed to discriminate among a
specific set of activities. Instead, it should capture
general properties of inertial signals that may be useful
across different activity recognition problems. For a
downstream task $d$, the programmed encoder can therefore
be combined with a task-specific classification head
$g_{\boldsymbol{\phi}_d}$:

\begin{equation}
    \hat{\mathbf{y}}_d =
    g_{\boldsymbol{\phi}_d}
    \left(
        f_{\boldsymbol{\theta}_{\mathrm{WSP}}}
        (\mathbf{x})
    \right).
\end{equation}

The same programmed encoder can thus be reused across
datasets with different activity vocabularies, while
each classification head is independently learned from
the corresponding labeled observations.
During weight construction, the LLM receives no labeled or unlabeled
sensor windows, dataset statistics, activity lists, pre-trained
weights, model outputs, or pilot or benchmark scores.

\begin{figure}[pos=t]
    \centering
    \definecolor{workflowlabelone}{RGB}{239,233,252}
    \definecolor{workflowlabeltwo}{RGB}{232,226,253}
    \definecolor{workflowlabelthree}{RGB}{232,231,253}
    \definecolor{workflowink}{RGB}{16,14,55}
    \newcommand{\workflowlabel}[2]{%
        \makebox(0,0)[l]{\setlength{\fboxsep}{0pt}\colorbox{#1}{%
            \parbox[c][.019\textwidth][c]{.164\textwidth}{%
                \raggedright\hspace{.0015\textwidth}\sffamily\bfseries\color{workflowink}%
                \fontsize{5.4}{6.1}\selectfont #2}}}}
    \begin{overpic}[width=\textwidth,permil]{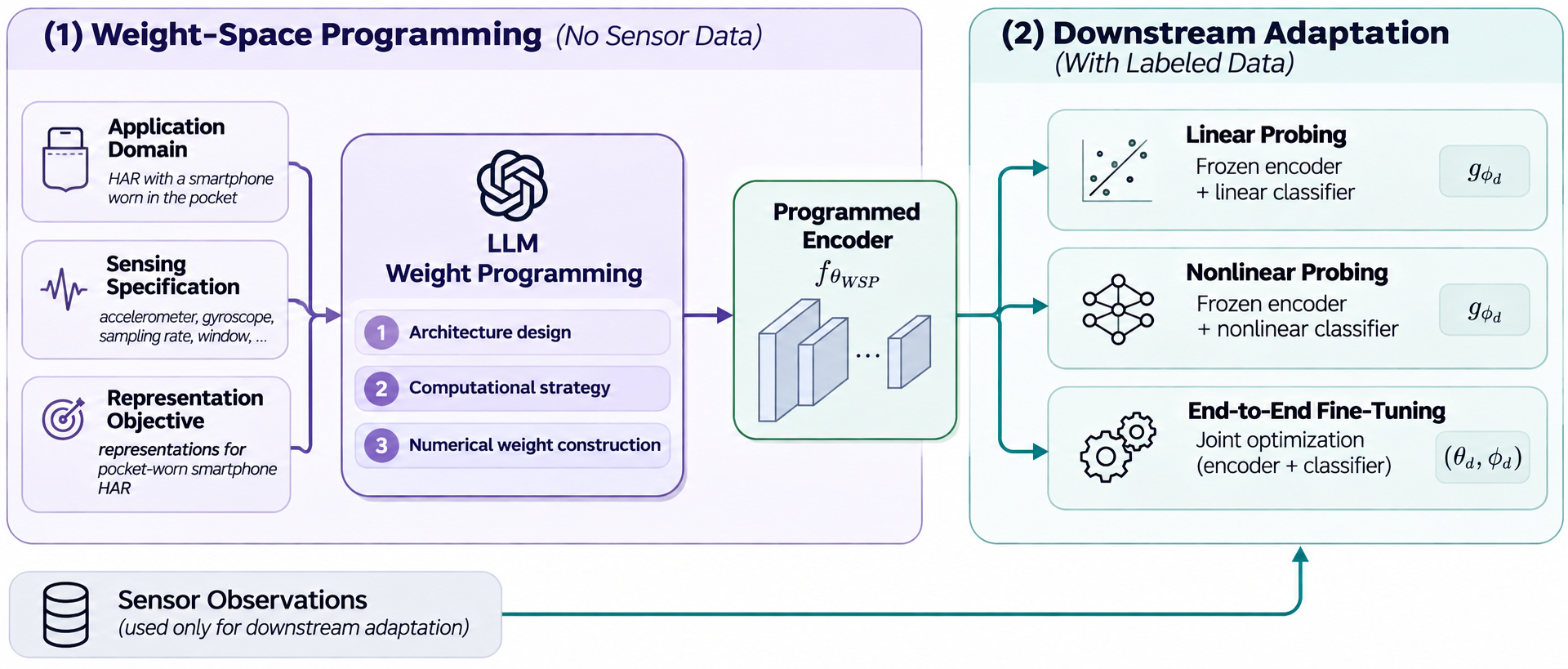}
        \put(259,214){\workflowlabel{workflowlabelone}{Optional architecture design}}
        \put(259,178){\workflowlabel{workflowlabeltwo}{Prompt formulation}}
        \put(259,142){\workflowlabel{workflowlabelthree}{Weight construction}}
    \end{overpic}
    \caption{Overview of representation-centric Weight-Space Programming for sensor-based HAR.}
    \label{fig:wsp-workflow}
\end{figure}

Figure~\ref{fig:wsp-workflow} illustrates the overall
approach, distinguishing the construction of the encoder
from its subsequent adaptation to downstream recognition
tasks.

\subsubsection{Sensing Configuration}

For the sake of this work, we selected a specific sensing configuration as input for the neural HAR encoders. Following Ek et al.~\cite{ek2025comparing}, we use 128 consecutive
samples at 50~Hz (2.56~s) with 50\% overlap between adjacent windows.
The six channels are accelerometer $X,Y,Z$ followed by gyroscope
$X,Y,Z$. Acceleration may include gravity. The weight-construction
prompts use a phone carried in a trouser pocket as a reference for
reasoning about movement. The encoder receives only the preprocessed
signals in chronological order, without placement or orientation metadata.

\subsection{Neural Architectures}
\label{sec:architectures}

To investigate WSP across different computational
structures, we consider seven neural architectures
belonging to two complementary categories.

\subsubsection{LLM-Designed Architectures}

The first category comprises five LLM-designed encoders covering MLP,
TCN, GRU, CNN--LSTM and Transformer families. These families were suggested by the LLM as references for the HAR domain. We then used the LLM to generate a specific TensorFlow/Keras~2 encoder architecture per family. Each encoder had to map a batch of shape $(B,128,6)$ to one
fixed-width embedding per window. Every path carrying information
from the input to the embedding had to include a programmable neural
transformation. Reshaping, pooling, activations, attention and residual
connections were permitted within these paths. The prompt left embedding
width, layer sizes and parameter count to LLM choices, subject to a
justification of capacity, information loss and programmability. Appendix~\ref{app:architectures} documents the layer paths and readouts of the five generated encoders.

\subsubsection{Established HAR Architectures}

Following Ek et al.~\cite{ek2025comparing}, we also considered two architectures
originally developed for sensor-based HAR:
iSPLInception~\cite{ispInception} and
HART~\cite{hart2023}. iSPLInception relies on inception-style convolutional
computations to extract signal patterns at different
temporal scales, while HART adopts attention-based
computations specifically designed for wearable sensor
processing.

Unlike the previous architectures, these models were
not designed with weight programming as an explicit
    objective. Their inclusion allows us to investigate
whether an LLM can program existing neural architectures
whose computational structures were originally
conceived for data-driven optimization.

Furthermore, pretrained checkpoints obtained through
self-supervised learning are available for these
architectures~\cite{ek2025comparing}, enabling direct
comparisons between weight programming and
sensor-data pre-training within the same
architectural structures.

Table~\ref{tab:architectures} summarizes the considered
architectures and their main characteristics.

\begin{table}[pos=t]\caption{Architecture inventory. Parameter counts are trainable encoder scalars, excluding the downstream head and persistent non-trainable state.}\label{tab:architectures}\centering\begin{tabular}{lllrr}\toprule Architecture & Origin & Family & Trainable parameters & Embedding dim. \\ \midrule MLP & LLM & Dense & 119,040 & 224 \\ TCN & LLM & Convolutional & 62,216 & 288 \\ GRU & LLM & Recurrent & 19,032 & 168 \\ CNN--LSTM & LLM & Hybrid & 83,056 & 256 \\ Transformer & LLM & Attention & 53,395 & 200 \\ iSPLInception & Existing & Convolutional & 1,437,536 & 256 \\ HART & Existing & Attention/hybrid & 1,242,232 & 192 \\ \bottomrule\end{tabular}\end{table}

\subsection{Programming Neural Representations}
\label{sec:programming}

We organize the agentic programming workflow into three stages:
(i) architecture design, when applicable,
(ii) formulation of the weight-construction prompt, and
(iii) weight construction. Appendix~\ref{app:programming} illustrates the instructions and constraints.

\subsubsection{Architecture Design}
\label{sec:architecture-design}

In a single interaction, the LLM designed the five encoder architectures
jointly. The design prompt used examples such as walking, jogging and
stair climbing to illustrate differences in rhythm, intensity and movement
order. It asked for representations that could transfer beyond those
examples. 

The following prompt excerpt illustrates the instructions
provided during architecture generation:

\begin{quote}
    \small
    \textit{Every path that carries information from the raw IMU input to the embedding
    must pass through at least one parameterized neural transformation whose weights
    can be programmed.}
\end{quote}

The design interaction returned one specification per family with
layer definitions, connectivity, dimensions, a rationale and proposed
synthetic checks. The author verified the Keras implementations before
the graphs and tensor manifests were fixed for weight construction.
For iSPLInception and HART, we used the existing architectures directly.

\subsubsection{Weight-Construction Prompt Formulation}
\label{sec:prompt-formulation}

Once the architecture is fixed, an LLM-assisted step generates a prompt
for a separate weight-construction interaction for each encoder. It
combines the sensing brief, representation objective, architecture
implementation, and tensor manifest. The prompts describe broad signal
properties to preserve, such as rhythm and cross-channel coordination.

The resulting weight-construction prompt included the following instruction:

\begin{quote}
    \small
    \textit{State the intermediate computations mathematically, derive the
    coefficients at the named tensor indices, and trace the resulting
    activations to the embedding.}
\end{quote}

For each encoder, the resulting prompt describes 
intended computations, the tensor indices and formulas that implement them, and the expected behavior on specified inputs.

\subsubsection{Weight Construction}
\label{sec:weight-construction}

During weight construction, the LLM uses the prompt generated in the previous step, and it identifies relevant signal computations and works out how to
express them through the trainable tensors and operations of the supplied
encoder. The agent produces the strategy and its executable constructor in the
same interaction.

For example, the programmed TCN captures short-term temporal relationships between acceleration and angular velocity along corresponding device axes.
For each axis, it computes the rectified difference between the current smoothed accelerometer magnitude and the corresponding gyroscope magnitude three samples earlier (60 ms).
These responses are averaged over successive 32-sample bins, preserving their coarse temporal organization within the window.

The resulting artifact is therefore a neural
network checkpoint that can be loaded and
executed independently of the LLM. To obtain a checkpoint, the LLM generates a Python constructor to form number arrays from explicit
formulas, such as finite-difference filters, delayed copies and
channel-routing coefficients. Each constructor populates the ordered
trainable tensors from their own formulas and serializes the
encoder-only weights as HDF5. 
The constructor is executed only to generate the checkpoint; subsequent feature extraction is performed entirely through the neural encoder.

The two code snippets below show examples from the TCN constructor. Each assignment modifies the kernel of its own
convolution, using the index order \texttt{[time instant, input channel,
output channel]}. 
\begin{quote}
\small
\begin{minipage}{\linewidth}
\begin{verbatim}
# Middle convolution: copy each axis magnitude from three samples back.
for i in range(6):
    kernel[1, 36+i, i] = 1

# Long convolution: subtract the other sensor's delayed magnitude.
for i in range(6):
    kernel[2, (i+3) % 6, 36+i] = -1
\end{verbatim}
\end{minipage}
\end{quote}


\subsection{Downstream Adaptation}
\label{sec:downstream-adaptation}

In the following, we describe the three different downstream adaptation strategies adopted in this work. All three protocols use categorical cross-entropy, Adam at
$5\times10^{-4}$, batches of $64$, at most $100$ epochs and early stopping
with patience $15$ (following parameters suggested in~\cite{ek2025comparing}).
Model selection is based on validation accuracy.

\paragraph{Linear probing.}
We fit a single softmax layer leveraging embeddings from the
frozen encoder. This probe measures how much activity information is
accessible through linear decision boundaries.

\paragraph{Nonlinear probing.}
The primary probe uses the head proposed in Ek et al.~\cite{ek2025comparing} on the same
frozen embeddings. The head has a width-1024 fully connected layer with
swish (SiLU), dropout of 0.3 during training, and one softmax output per
activity class. 

\paragraph{End-to-end fine-tuning.}
Each fit optimizes both the encoder and the nonlinear head on the
target's labeled training windows.

\section{Experimental Evaluation}
\label{sec:eval}

\subsection{Research Questions}

Our experimental evaluation addresses five research questions:

\begin{description}
    \item[RQ1.] Can directly programmed neural encoders produce useful representations for downstream HAR without sensor-data pre-training?
    \item[RQ2.] To what extent can WSP produce useful representations across different neural architectures?
    \item[RQ3.] How do programmed representations compare with handcrafted features, self-supervised encoders, and sensor foundation models when labeled training data are limited?
    \item[RQ4.] Can programmed weights provide advantageous initializations for end-to-end supervised learning?
    \item[RQ5.] How does the organization of programmed weights contribute to downstream utility, and what representational properties characterize the resulting embeddings?
\end{description}

\subsection{Experimental Setup}
\label{sec:experimental-setup}

\subsubsection{LLM}

For the three WSP stages described in Section~\ref{sec:method}, we used GPT-6.2 Astra with \textit{Extra High} reasoning through the OpenAI Codex harness.

\subsubsection{Datasets and Preprocessing}

We reuse the downstream training framework of Ek et al.~\cite{ek2025comparing} and evaluate six HAR datasets: UCI-HAR~\cite{reyesortiz2015hapt}, MotionSense~\cite{malekzadeh2019motionsense}, HHAR~\cite{stisen2015hhar}, RealWorld~\cite{sztyler2016realworld}, PAMAP2~\cite{reiss2012pamap2}, and MobiAct v2~\cite{chatzaki2017mobiact}. Table~\ref{tab:datasets} summarizes the characteristics of these datasets.

The datasets include pocket, waist and ankle placements. We reuse each programmed encoder across all six datasets and train a separate classifier for each dataset.

We modified the preprocessing of Ek et al.~\cite{ek2025comparing} to split the recordings chronologically before windowing. We use nominal training, validation, and test proportions of 70\%, 10\%, and 20\%, with a 2.56~s exclusion gap at each boundary. Appendix~\ref{app:benchmark} describes the dataset-specific adjustments. We extract 128-sample windows with a stride of 64 samples within each block and fit normalization on the training partition alone. 

Our experimental setting reflects longitudinal deployment in which classifiers trained on earlier examples predict activities in later recordings from the same user population. While generalization to unseen participants remains an open question, the cross-subject retrieval analysis (Section~\ref{sec:results-embeddings}) tests whether frozen embeddings group activities across individuals.

\begin{table}[pos=!htbp]
  \caption{Dataset characteristics.}
  \label{tab:datasets}
  \centering
  \begin{tabular}{lrr}
    \toprule
    Dataset & Test participants & Classes  \\
    \midrule
    UCI-HAR & 30 & 6  \\
    MotionSense & 24 & 6  \\
    HHAR & 9 & 6  \\
    RealWorld waist & 15 & 8 \\
    PAMAP2 & 8 & 10  \\
    MobiAct v2 & 61 & 7  \\
    \bottomrule
  \end{tabular}
\end{table}

\subsubsection{Baselines}

We compare WSP with four alternative approaches to constructing sensor representations:

\begin{itemize}
    \item \textbf{Random encoders (Random).}
    For each architecture, we consider a randomly initialized encoder. This baseline allows us assessing whether WSP provides more useful representations than conventional architecture-specific initialization under identical downstream adaptation protocols.
    For the LLM-designed architectures, we use Glorot-uniform initialization for kernels and attention tables, including the Transformer's relative and positional biases. We initialize affine and recurrent biases to zero. For iSPLInception and HART, we retain the initialization schemes of their released implementations (Appendix~\ref{app:benchmark}).

    \item \textbf{LLM-assisted handcrafted features.}
    An LLM selected the features for this baseline, drawing on the time- and frequency-domain families described by Anguita et al.~\cite{anguita2013public}. We compute the selected descriptors with fixed formulas on the same normalized inertial windows used by the neural encoders. Each window yields 137 features: 56 time-domain statistics, 16 sample-to-sample variation features, 48 frequency-domain statistics, 15 cross-axis correlations, and two signal intensity features. The first three groups use the six sensor axes and the two magnitudes of the normalized acceleration and gyroscope vectors. 

    \item \textbf{Masked Autoencoders (MAE).}
    We reuse the iSPLInception and HART checkpoints released by Ek et al.~\cite{ek2025comparing}, pre-trained with a leave-one-dataset-out protocol. For each architecture and target dataset, we use the checkpoint that excludes the corresponding dataset in the upstream release.  Thus, unlike the single WSP checkpoint reused across all targets, the MAE encoder differs by target and has been exposed to sensor data from the other five datasets in the release. Their inclusion enables architecture-matched comparisons between random initialization, direct weight programming, and self-supervised pre-training.

    \item \textbf{Sensor foundation models (FM).}
    We consider two complementary foundation models: NormWear~\cite{luo2026normwear}, which targets heterogeneous wearable sensing modalities, and IMUDINO-85M~\cite{ye2026imudino}, which specifically targets inertial sensing. These models provide reference points for the capabilities of general-purpose and modality-specialized sensor pre-training, respectively.
    The published pre-training corpus lists for these models include none of the six benchmark datasets. We use the released NormWear \texttt{normwear\_pretrain\_ckpt.pth} (v1.0.0-alpha) and IMUDINO-85M \texttt{imudino.pt} (revision \texttt{d351722}). 
\end{itemize}



\subsubsection{Downstream Evaluation}

Section~\ref{sec:downstream-adaptation} defines the three downstream adaptation protocols. We apply linear and nonlinear probing to all representations and use end-to-end fine-tuning for architecture-matched comparisons involving WSP, Random, and MAE.

The training budget specifies how many labeled windows are used to train the classifier: 1, 10, 25, or 100 per activity class, or the complete eligible training set. 
Within each architecture-matched comparison, conditions use the same labeled training windows and initial head weights. Each experimental condition is evaluated over five downstream seeds, using the same programmed checkpoint across all seeds for each WSP architecture.
%
We report macro-F1 as the primary recognition metric. Appendix~\ref{app:statistics} describes the confidence interval estimation procedure. Overall results are obtained by assigning equal weight to each dataset and, where applicable, each training budget. In addition to absolute performance, we report the difference between WSP and its architecture-matched Random counterpart in macro-F1 percentage points. Appendix~\ref{app:results} reports additional performance results.
Within each seed, the limited-budget training sets are nested by class. 

\subsubsection{Embedding Space Analysis}

We analyze the intrinsic properties of frozen representations using two complementary metrics. Appendix~\ref{app:embeddings} gives additional analysis details.

\textbf{Cross-subject Precision@10.}
For each test embedding, we retrieve its ten nearest neighbors among training embeddings using Euclidean distance, excluding all reference windows belonging to the query participant. The query-level precision is defined as

\begin{equation}
    P_i@10 =
    \frac{1}{10}
    \sum_{j\in\mathcal{N}^{\neg s_i}_{10}(i)}
    \mathbb{I}(y_j=y_i),
\end{equation}

where $\mathcal{N}^{\neg s_i}_{10}(i)$ denotes the nearest training embeddings excluding participant $s_i$. We first average precision within each activity class and then across classes. This metric evaluates whether representations naturally organize sensor windows according to activity across participants.

\textbf{Effective rank.}
We characterize how broadly variation is distributed across embedding directions.
The embedding matrix is formed from test-partition embeddings and centered column-wise before singular value decomposition.
Given the singular values $\sigma_1,\ldots,\sigma_r$ of an embedding matrix $\mathbf{Z}$, effective rank is defined as

\begin{equation}
    p_j =
    \frac{\sigma_j}{\sum_{\ell=1}^{r}\sigma_\ell},
    \qquad
    \mathrm{erank}(\mathbf{Z}) =
    \exp\left(-\sum_{j=1}^{r}p_j\log p_j\right).
\end{equation}

Unlike cross-subject Precision@10, effective rank does not require activity labels. We interpret the two metrics jointly, since distributing variation across more embedding dimensions does not necessarily yield more activity-discriminative representations.






\subsection{Utility of Programmed Representations}
\label{sec:results-nonlinear}

\begin{figure}[pos=h]
    \centering
    \begin{subfigure}[t]{.60\linewidth}
        \vspace{0pt}
        \centering
        \includegraphics[width=\linewidth]{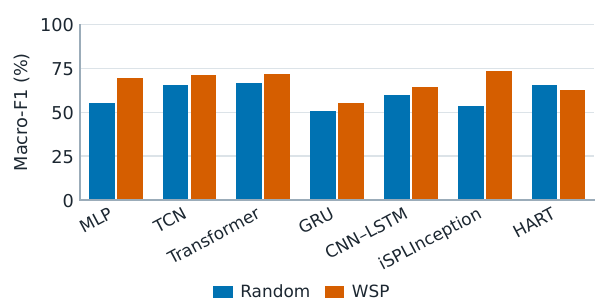}
        \caption{Absolute macro-F1}
        \label{fig:overall-probe-performance-a}
    \end{subfigure}\hfill
    \begin{subfigure}[t]{.38\linewidth}
        \vspace{0pt}
        \centering
        \includegraphics[width=\linewidth]{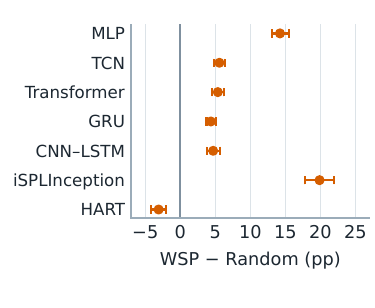}
        \caption{Paired WSP--Random differences}
        \label{fig:overall-probe-performance-b}
    \end{subfigure}
    \caption{Nonlinear probing averaged across six datasets, five training budgets, and five downstream seeds. Error bars in (\subref{fig:overall-probe-performance-b}) show pointwise 95\% confidence intervals.}
    \label{fig:overall-probe-performance}
\end{figure}

We first assess the utility of directly programmed neural representations by comparing WSP with architecture-matched Random encoders under nonlinear probing.
Figure~\ref{fig:overall-probe-performance} shows the macro-F1 score averaged across all five training budgets, six datasets, and five downstream seeds. We observe that WSP improves upon Random for six of the seven architectures.

The highest macro-F1 is achieved by iSPLInception (73.5\%), followed by Transformer (71.8\%) and TCN (71.1\%). However, absolute recognition performance alone does not capture the contribution of weight programming, since randomly initialized encoders exhibit substantially different levels of performance across architectures.
The largest improvements over Random are observed for iSPLInception (+19.89 pp) and MLP (+14.24 pp), followed by TCN (+5.59 pp), Transformer (+5.36 pp), CNN-LSTM (+4.70 pp), and GRU (+4.37 pp). Conversely, HART exhibits a negative effect (-3.09 pp). For all seven architectures, the $95\%$ confidence intervals exclude zero.

The multiscale convolutional structure of iSPLInception provides computational primitives through which temporal signal-processing operations can be expressed relatively directly by the LLM. Conversely, we hypothesize that several architectural properties of HART complicate direct weight construction. Patch-based processing requires encoding local signal properties and integrating temporal relationships across patches, while repeated layer normalization may attenuate physically meaningful cues such as signal amplitude and motion intensity. Furthermore, coordinating sensor-specific attention, liteFormer convolutions, and accelerometer-gyroscope feature rearrangement across layers is likely harder to derive analytically than iSPLInception's multiscale convolutional structure. Verifying which of these mechanisms drives HART's degradation through layer-wise activation diagnostics remains an open direction for future work.

Overall, these results demonstrate the potential of direct weight construction to produce informative frozen HAR representations without sensor-data pre-training (RQ1). The magnitude of the improvements varies substantially across programmed encoders, highlighting the importance of understanding how different neural architectures and programming strategies support knowledge-driven representation construction (RQ2).

\begin{figure}[pos=!htbp]
    \centering
    \includegraphics[width=\columnwidth]{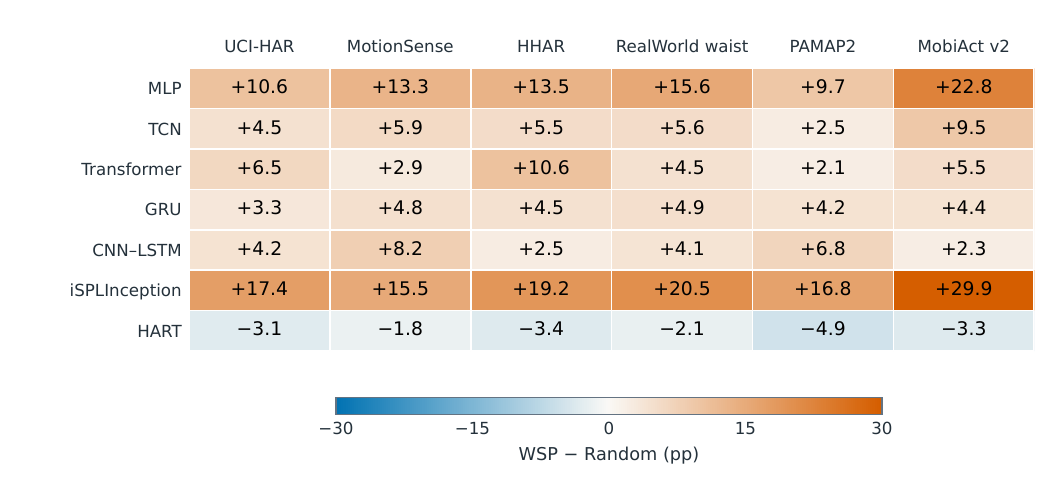}
    \caption{Architecture-matched macro-F1 differences between WSP and Random encoders for each dataset, averaged across training budgets and downstream seeds.}
    \label{fig:dataset-probe-heatmap}
\end{figure}

Figure~\ref{fig:dataset-probe-heatmap} provides a dataset-level breakdown of the contribution of WSP.
Averaged over the five training budgets, the direction of the effect is consistent across all six datasets for every architecture. WSP improves upon Random in all 36 architecture--dataset combinations involving MLP, TCN, Transformer, GRU, CNN--LSTM, and iSPLInception, while consistently underperforming Random for HART.
The largest improvements range from 15.5 to 29.9 pp for iSPLInception and from 9.7 to 22.8 pp for MLP. In contrast, the degradation observed for HART ranges from 1.8 to 4.9 pp.

The consistent contrast between iSPLInception and HART across datasets with different populations, acquisition conditions, and activity vocabularies suggests that the effectiveness of the programmed computations is not restricted to individual target datasets.

\subsubsection{Effect of the Labeled Training Budget}

\begin{figure}[pos=!htbp]
    \centering
    \includegraphics[width=.90\linewidth]{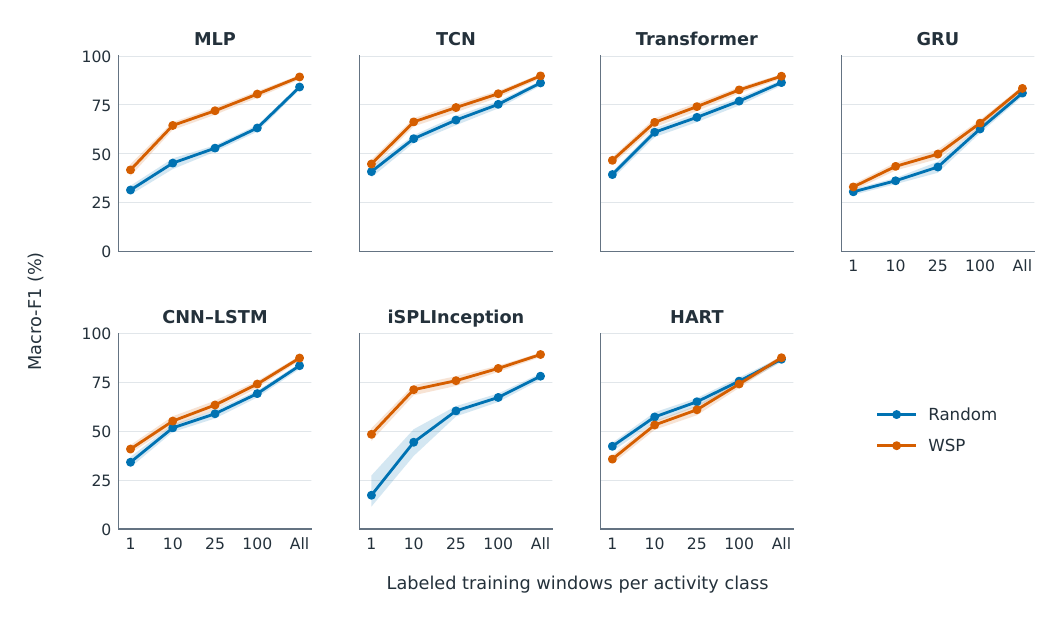}
    \caption{Absolute nonlinear-probe macro-F1 for programmed and randomly initialized encoders across training budgets, averaged over six datasets and five downstream seeds. Bands show pointwise 95\% intervals for individual method scores.}
    \label{fig:nonlinear-scarcity}
\end{figure}

Figure~\ref{fig:nonlinear-scarcity} reports nonlinear probing performance across the five training budgets.
Gains are generally larger at smaller labeled training budgets. This pattern is particularly evident for iSPLInception and MLP.

As more labeled windows enter training, the differences between WSP and Random tend to decrease. 
Nevertheless, the programmed representations retain advantages over Random for several architectures even when using the complete training set.

The paired pointwise $95\%$ intervals favor WSP over Random for six architectures at all five budgets. HART trails Random at the four budgets with limited labeled training data. Its difference with all eligible training labels is +0.79 pp (95\% CI [$-0.38$, 1.95]).

\subsubsection{Comparison with Established Representations}
\label{sec:nonlinear-reference-comparison}

Based on its consistent improvements over Random in the preceding analysis, we select iSPLInception as an exploratory case study to investigate the potential of WSP relative to established representation construction approaches.

\begin{figure}[pos=!htbp]
    \centering
    \includegraphics[width=.90\linewidth]{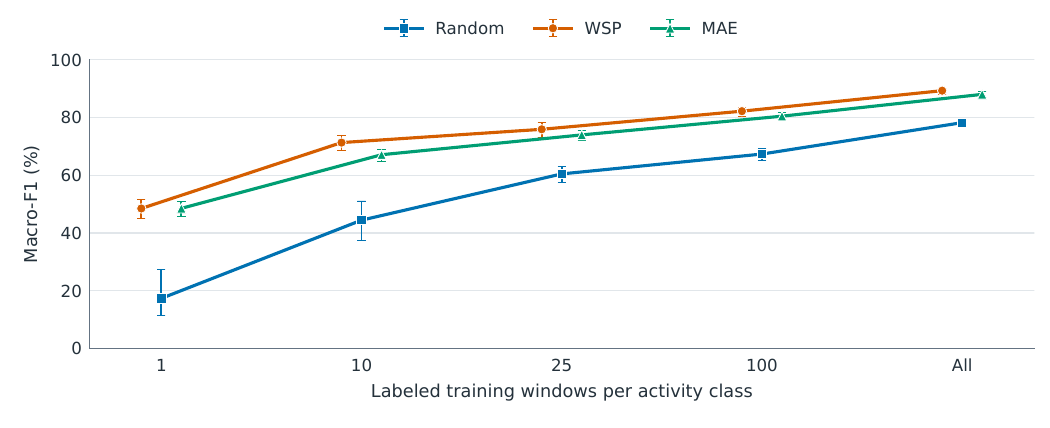}
    \caption{Nonlinear probing of iSPLInception across training budgets. Each point averages macro-F1 over six datasets and five downstream seeds. Error bars show pointwise 95\% bootstrap confidence intervals for each initialization.}
    \label{fig:nonlinear-ispl-mae}
\end{figure}

Figure~\ref{fig:nonlinear-ispl-mae} compares three alternative weight construction mechanisms within the same neural architecture.

With one labeled training window per activity class, WSP and MAE achieve nearly identical macro-F1 scores (48.49\% and 48.54\%, respectively). With ten labeled training windows per class, WSP reaches 71.33\%, outperforming Random by 26.89 percentage points (paired 95\% CI: [18.81, 34.66]) and MAE by 4.21 percentage points (paired 95\% CI: [2.44, 5.87]). WSP maintains higher point estimates than MAE across the remaining training budgets.
This result is particularly noteworthy because the programmed encoder achieves competitive or higher recognition performance than its self-supervised counterpart without requiring sensor observations during weight construction.

\begin{figure}[pos=!htbp]
    \centering
    \includegraphics[width=\columnwidth]{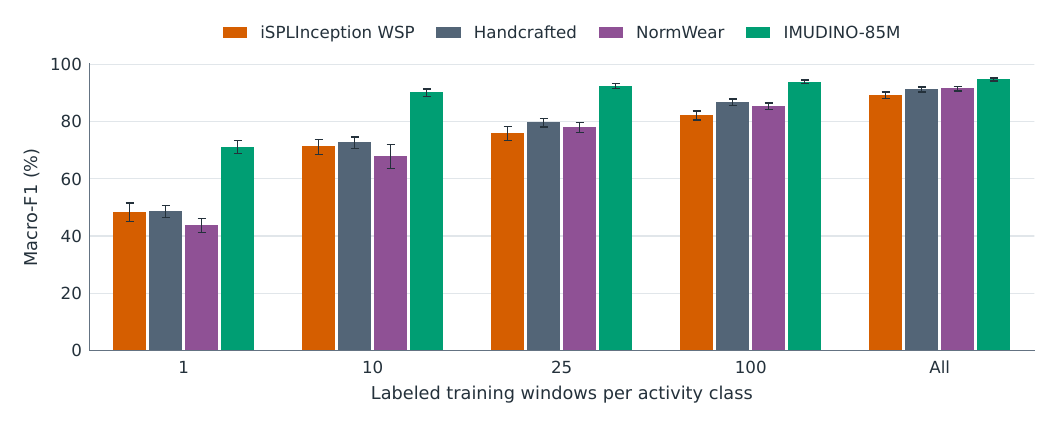}
    \caption{Nonlinear probing of iSPLInception WSP, handcrafted features, NormWear, and IMUDINO-85M. Bars show mean macro-F1 across six datasets and five downstream seeds. Error bars show pointwise 95\% bootstrap confidence intervals for each representation.}
    \label{fig:nonlinear-reference-comparison}
\end{figure}

Figure~\ref{fig:nonlinear-reference-comparison} contextualizes the performance of iSPLInception WSP relative to handcrafted features and sensor foundation models.

At ten training windows per class, iSPLInception WSP trails handcrafted features by 1.39~pp and leads NormWear by 3.27~pp. Both paired 95\% intervals include zero. At one window per class, the interval includes zero for handcrafted features and favors WSP over NormWear. At 25, 100 and all eligible training windows per class, both baselines outperform WSP, with paired intervals excluding zero. IMUDINO-85M achieves the highest macro-F1 at every budget.

\paragraph{RQ3.} Direct weight programming can produce representations competitive with established knowledge-driven and data-driven alternatives under limited labeled training data, including architecture-matched self-supervised pre-training. However, the performance of IMUDINO-85M demonstrates that large-scale sensor-data pre-training remains valuable for constructing highly discriminative representations.

\subsubsection{Effect of the Labeled Validation Budget}
\label{sec:validation-budget}

In the previous experiments, we used the full labeled validation partition for model selection even when labeled training data are limited. However, access to a fully labeled validation partition is impractical as well in scenarios characterized by severe label scarcity.

Indeed, a smaller validation set can make the choice of checkpoint more sensitive to individual windows. Hence, we test whether WSP's advantage persists with fewer labeled validation windows using frozen iSPLInception and nonlinear probing. We kept the original ten training windows per activity and sampled ten windows per activity without replacement from the separate validation partition. For each dataset and seed, WSP, Random, and MAE used the same validation subset. We retained the original validation-accuracy selection rule and test partition.

\begin{table}[pos=!htbp]
    \centering
    \small
    \caption{Validation-budget sensitivity for frozen iSPLInception with the nonlinear head. Results average six datasets and five paired downstream seeds (Macro F1). Contrasts and changes from full to limited validation are in percentage points (pp). Brackets give paired pointwise 95\% confidence intervals.}
    \label{tab:validation-budget}
    \begin{tabular}{@{}lrrr@{}}
        \toprule
        Estimate & Full validation & 10 per activity & Change [95\% CI] \\
        \midrule
        WSP              & $71.33$  & $67.83$  & $-3.50$ $[-5.93, -1.48]$ \\
        Random           & $44.44$  & $38.57$  & $-5.87$ $[-10.26, -1.04]$ \\
        MAE              & $67.12$  & $66.55$  & $-0.57$ $[-1.97, 0.95]$ \\
        \bottomrule
    \end{tabular}
\end{table}

With the limited validation set, WSP retained a $29.26$ pp advantage over Random (95\% CI [23.36, 35.75], Table~\ref{tab:validation-budget}). Macro-F1 declined by 0.57 pp for MAE and 3.50 pp for WSP, a paired difference in losses of 2.93 pp (95\% CI [0.41, 5.72]). With limited validation labels, the estimated WSP--MAE difference in macro-F1 was $+1.28$ percentage points (paired 95\% CI [$-1.29$, 3.72]).

\subsection{Linear Accessibility of Activity Information}
\label{sec:results-linear}

\begin{figure}[pos=!htbp]
    \centering
    \begin{subfigure}[t]{.60\linewidth}
        \vspace{0pt}
        \centering
        \includegraphics[width=\linewidth]{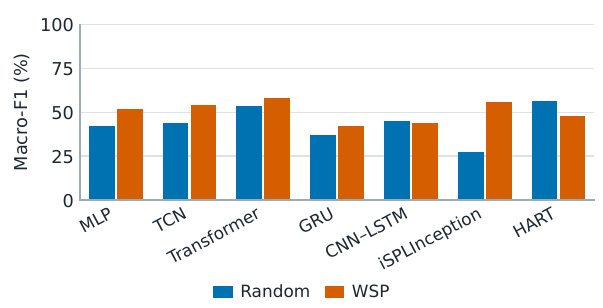}
        \caption{Architecture-matched Random and WSP}
        \label{fig:linear-overall-a}
    \end{subfigure}\hfill
    \begin{subfigure}[t]{.38\linewidth}
        \vspace{0pt}
        \centering
        \includegraphics[width=\linewidth]{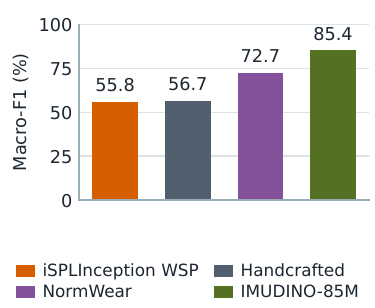}
        \caption{Contextual references}
        \label{fig:linear-overall-b}
    \end{subfigure}
    \caption{Absolute linear-probe macro-F1 averaged across six datasets, five training budgets, and five downstream seeds.}
    \label{fig:linear-overall}
\end{figure}

Figure~\ref{fig:linear-overall-a} summarizes linear probing performance for WSP and matched Random across architectures.

Linear probing confirms that the benefits of WSP extend beyond the use of nonlinear classifiers. Programmed weights outperform random initialization for MLP, TCN, GRU, and iSPLInception, with paired 95\% confidence intervals excluding zero. The largest improvement is again observed for iSPLInception, whose mean macro-F1 increases from 27.42\% to 55.81\% (+28.39 pp, paired 95\% CI [25.90, 30.75]), with consistent gains across all six datasets. HART remains the least successful case, trailing Random by 8.34 pp.

As shown in Figure~\ref{fig:linear-overall-b}, iSPLInception WSP achieves performance close to handcrafted features (56.66\%), whereas NormWear and IMUDINO-85M perform substantially better (72.65\% and 85.38\%, respectively). The advantage of sensor-data pre-training also emerges in the architecture-matched comparison: at ten labeled windows per class, iSPLInception WSP trails MAE by 14.77 pp (paired 95\% CI [$-18.87$, $-10.63$]), despite outperforming it under nonlinear probing.

These findings suggest that WSP can encode activity-related information into neural representations even when such information is less accessible through linear discrimination than in the evaluated sensor-data-pretrained counterparts.

\subsection{Programmed Weights as Neural Network Initializations}
\label{sec:results-finetuning}

We next investigate whether the benefits of WSP extend beyond frozen representation extraction by allowing the programmed weights to be adapted through end-to-end supervised learning.

\begin{figure}[pos=!htbp]
    \centering
    \begin{subfigure}[t]{.60\linewidth}
        \vspace{0pt}
        \centering
        \includegraphics[width=\linewidth]{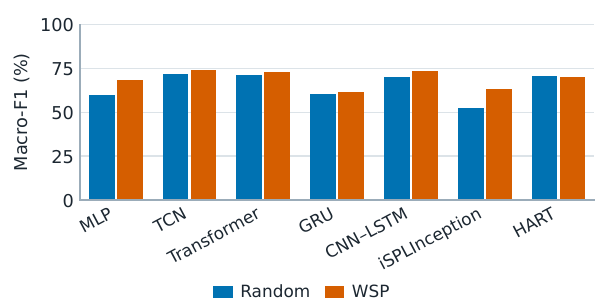}
        \caption{Random and WSP averaged across five budgets}
        \label{fig:finetuning-a}
    \end{subfigure}\hfill
    \begin{subfigure}[t]{.38\linewidth}
        \vspace{0pt}
        \centering
        \includegraphics[width=\linewidth]{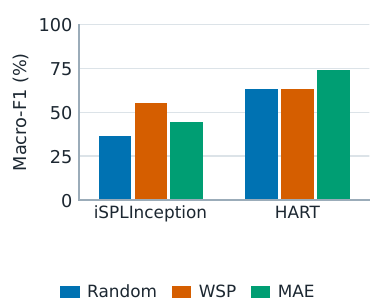}
        \caption{Matched MAE at 10 windows per class}
        \label{fig:finetuning-b}
    \end{subfigure}
    \caption{Absolute end-to-end fine-tuning macro-F1 across six datasets and five downstream seeds. The right panel includes the two architectures with target-excluded MAE checkpoints.}
    \label{fig:finetuning}
\end{figure}

In this setting, the distinction between WSP and Random concerns the initial backbone parameter configuration. Both models undergo supervised optimization using the same downstream learning procedure. Figure~\ref{fig:finetuning-a} summarizes the results.

The paired pointwise intervals favor WSP over Random for six architectures. iSPLInception (+11.10 pp, paired 95\% CI [9.25, 13.04]) and MLP (+8.61 pp, [8.09, 9.08]) exhibit the largest improvements. HART trails Random overall ($-0.57$ pp, [$-1.03$, $-0.11$]), with intervals spanning zero at each budget.

At ten labeled training windows per class (Figure~\ref{fig:finetuning-b}), iSPLInception initialized with WSP achieves 55.51\% macro-F1, compared with 36.38\% for Random and 44.44\% for MAE.\footnote{Fine-tuned MAE and frozen nonlinear Random both round to 44.44\% at two decimal places. Their macro-F1 scores are 44.43669\% and 44.44148\%, respectively, to five decimal places.} For HART, MAE achieves 74.26\%, while WSP and Random achieve 63.02\% and 63.29\%, respectively.

For iSPLInception, the WSP--Random difference decreases from +19.12~pp at ten windows per class (paired 95\% CI [16.32, 22.01]) to +0.18~pp with all eligible training windows ([$-0.62$, 0.97]). The WSP--MAE difference changes direction. WSP leads by 9.04~pp at one window per class ([4.53, 13.73]) and 11.07~pp at ten ([7.52, 14.23]). At 25 windows, the difference favors MAE ($-6.67$~pp [$-10.22$, $-3.10$]). At 100 windows and with all eligible training windows, both WSP--MAE intervals include zero.

\paragraph{RQ4.} Programmed weights can provide advantageous initializations for supervised learning, particularly under limited labeled training data. Beyond their utility as frozen feature extractors, these results demonstrate that knowledge-driven weight construction can complement subsequent gradient-based optimization.

\subsection{Intrinsic Properties of Programmed Representations}
\label{sec:results-embeddings}

The downstream evaluation reveals substantial differences in the utility and linear accessibility of the considered representations. We now investigate whether such differences are reflected in the intrinsic structure of their embedding spaces.

\subsubsection{Cross-Subject Activity Structure}

To quantify activity neighborhood structure, we compute cross-subject Precision@10 across the six datasets.

\begin{figure}[pos=!htbp]
    \centering
    \includegraphics[width=.94\linewidth]{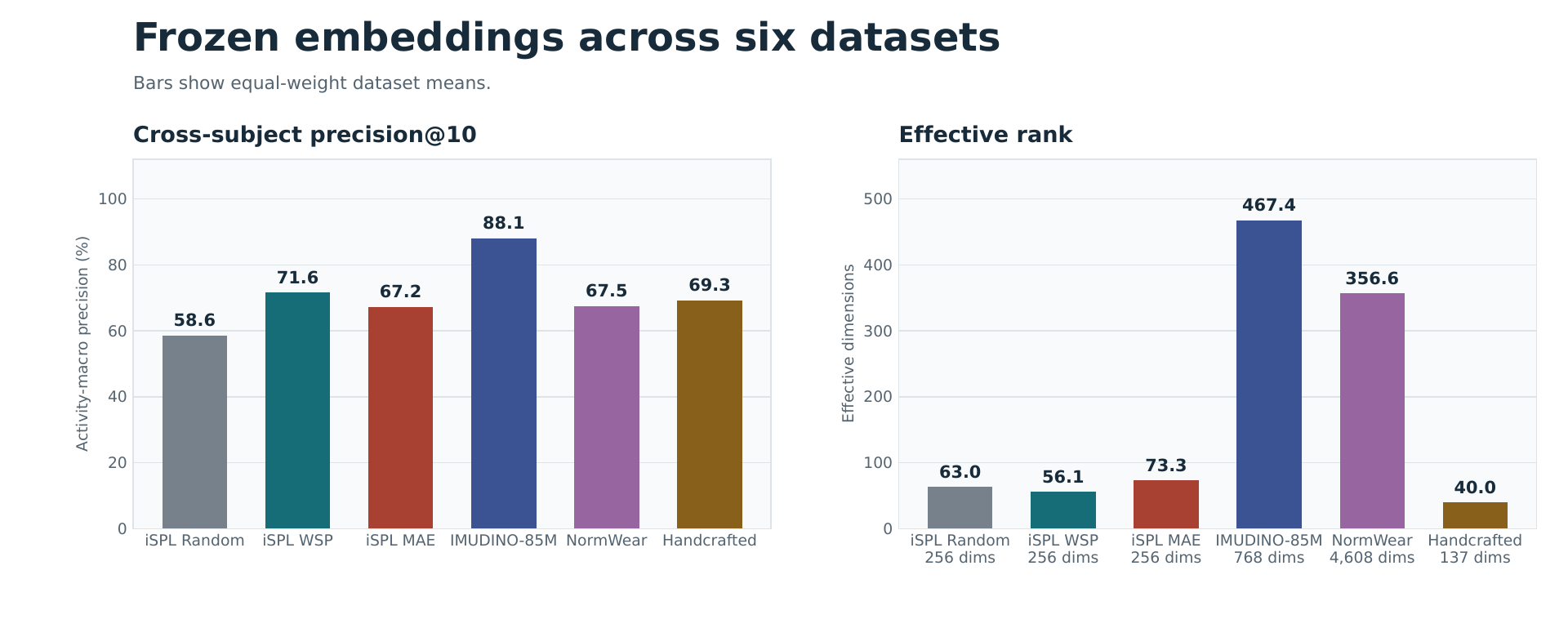}
    \caption{Cross-subject Precision@10 and effective rank for six representations. Bars show descriptive means with equal weight across the six datasets. The iSPLInception Random bar in each panel averages five matched initializations. Labels in the effective-rank panel give the embedding width.}
    \label{fig:embedding-properties}
\end{figure}

As shown in Figure~\ref{fig:embedding-properties}, iSPLInception WSP achieves a cross-subject Precision@10 of 71.6\%, compared with 58.6\% for matched Random, 67.2\% for its MAE counterpart, and 67.5\% for NormWear.

Handcrafted features exhibit a comparable neighborhood structure, achieving a cross-subject Precision@10 of 69.3\%. Conversely, IMUDINO achieves the strongest result, with 88.1\%, consistently with its superior downstream recognition performance.

\subsubsection{Effective Dimensionality}

The improved activity neighborhood structure of iSPLInception WSP does not result from a higher effective dimensionality. Its effective rank is 56.1, compared with 63.0 for Random and 73.3 for MAE, despite all three encoders producing 256-dimensional embeddings. Nevertheless, WSP improves cross-subject Precision@10 over Random by 13.03 pp, with paired confidence intervals favoring WSP across all six datasets.

These findings suggest that WSP can organize activity-related information within a relatively compact representation space. Interestingly, despite its lower effective rank, iSPLInception WSP also exhibits more activity-consistent neighborhoods than MAE, while achieving weaker linear probing performance. This indicates that weight programming and self-supervised pre-training can organize discriminative information differently.

A higher effective dimensionality is not necessarily associated with better activity neighborhood structure, as also illustrated by NormWear. IMUDINO, however, achieves the highest values for both metrics.

\subsection{Mechanistic Probes of Programmed Weight Structure}
\label{sec:weight-structure}

We use weight permutations to test whether downstream utility depends on how WSP arranges its coefficients. Starting from the evaluated MLP and iSPLInception checkpoints, we construct perturbations at the level of a readout, temporal filters, or entire kernels. Each perturbation preserves every kernel's multiset of signed coefficients, including zeros, and hence its Frobenius norm. The graph and parameter arrays other than the kernels stay fixed. In each comparison we freeze the encoder and fit a fresh nonlinear head with ten training windows per activity, the full original validation partition, and the same training cohorts and initial head weights. Each fixed permutation is crossed with all six temporal datasets and five downstream seeds. We average multiple fixed permutations within each participant-and-seed bootstrap draw. 

\begin{table}[pos=!htbp]
    \centering
    \small
    \caption{Weight-permutation controls under the frozen nonlinear probe. Macro-F1 averages targets, seeds, and the fixed permutations. Differences from the original WSP checkpoint are in percentage points (pp), with paired pointwise 95\% confidence intervals. The harmonic and fixed-offset controls each use one permutation. The other controls each use two.}
    \label{tab:weight-structure}
    \begin{tabular}{@{}lrr@{}}
        \toprule
        Condition & Macro-F1 (\%) & WSP minus condition [95\% CI] (pp) \\
        \midrule
        \multicolumn{3}{@{}l}{\textit{MLP}} \\
        Original WSP                    & 64.49 & --- \\
        Random                          & 45.23 & $+19.26$ $[16.82, 22.15]$ \\
        Harmonic readout shuffle        & 64.63 & $-0.14$ $[-0.67, 0.33]$ \\
        Global shuffle                  & 44.97 & $+19.52$ $[17.18, 21.96]$ \\
        \midrule
        \multicolumn{3}{@{}l}{\textit{iSPLInception}} \\
        Original WSP                    & 71.33 & --- \\
        Random                          & 44.44 & $+26.89$ $[18.81, 34.66]$ \\
        Fixed-offset shuffle            & 70.76 & $+0.57$ $[-0.02, 1.16]$ \\
        Within-filter shuffle           & 69.47 & $+1.86$ $[0.97, 2.86]$ \\
        Unrestricted global shuffle     & 24.86 & $+46.47$ $[43.78, 48.87]$ \\
        Global shuffle on active positions & 18.32 & $+53.01$ $[47.30, 58.41]$ \\
        \bottomrule
    \end{tabular}
\end{table}

\subsubsection{MLP}

To investigate whether the effectiveness of the programmed MLP depends on the specific arrangement of its weights, we consider two types of perturbation. First, we reorder the eight patch blocks feeding the 24 outputs associated with the first two Fourier harmonics. This localized perturbation has negligible impact on downstream performance (Table~\ref{tab:weight-structure}).

Conversely, independently shuffling all coefficients within each of the three weight matrices eliminates the advantage of WSP over Random, with macro-F1 dropping by 18.82 and 20.22 pp across the two permutations. The resulting performance is close to that of Random, with no clear evidence of a difference (mean difference of $-0.26$ pp, 95\% CI [$-2.89$, $+2.37$]).

Since these permutations preserve the coefficient distributions and sparsity of each weight matrix, the observed advantage of WSP depends on how the LLM arranges numerical parameters to implement and combine neural computations, rather than merely on the statistical properties of the generated weights.

\subsubsection{iSPLInception}

For iSPLInception, we first perturb the temporal kernels through localized permutations, either preserving or altering the temporal offsets of their coefficients. Both controls largely preserve embedding variation and downstream performance, with macro-F1 decreasing by at most 1.86 pp.

Conversely, global permutations within each of the 27 kernels reduce macro-F1 from 71.33\% to 24.86\%, substantially below Random (44.44\%). To investigate whether this degradation results from moving coefficients to positions that exclusively receive zero padding, we repeat the experiment while restricting temporal permutations to active input channels and reachable offsets. Despite preserving the reachability of all temporal nonzero coefficients, performance further decreases to 18.32\%. Both global controls also substantially reduce embedding variation.

These results support, on another architecture, that preserving the numerical values, sparsity, and reachability of programmed coefficients is insufficient to retain the benefits of WSP. Rather, their specific arrangement across filters, channels, and temporal offsets plays a fundamental role in constructing useful representations.

\paragraph{RQ5.} The downstream utility of the evaluated programmed encoders depends on the specific organization of their numerical parameters. Moreover, the embedding analysis reveals that WSP can produce representations with stronger local activity structure than self-supervised pre-training, despite lower effective dimensionality and weaker linear accessibility.

\section{Discussion and Limitations}\label{sec:discussion}

\subsection{Direct Representation Programming as an Emerging LLM Capability}

Our findings demonstrate that useful HAR neural representations can be constructed without optimizing encoder parameters on sensor observations. The consistent improvements over architecture-matched random encoders across multiple datasets suggest that direct weight construction can exploit prior knowledge about sensing and human movement to facilitate downstream learning.

The competitive performance of the handcrafted baseline (Section~\ref{sec:nonlinear-reference-comparison}) supports the discriminative value of established knowledge about inertial signals and human movement, and is consistent with recent evidence from IMU-based HAR~\cite{feng2026sensorlayouts,yao2026featureanchors}. Both the handcrafted baseline and WSP use domain knowledge elicited from an LLM. In the baseline, the LLM selects established descriptors, which are computed as explicit functions of the input. In WSP, the LLM devises a computational strategy and constructs new encoder parameters that implement it. Knowledge is transferred through the computations those parameters implement across layers.

WSP can thus be interpreted as automated neural feature engineering. By distributing and composing signal-processing operations across layers, WSP produces reusable neural representations without optimizing encoder parameters on sensor observations. The resulting encoders can be used as frozen feature extractors or as starting points for gradient-based optimization.

A practical distinction is that the programmed encoder is differentiable and can be fine-tuned as more labels become available (Section~\ref{sec:results-finetuning}), but this flexibility does not guarantee a gain. 

\subsection{Functional Validity and Stability of Programmed Knowledge}

The exploratory weight permutations in Section~\ref{sec:weight-structure} show that coefficient placement contributes to the downstream utility of the evaluated MLP and iSPLInception checkpoints. The global MLP shuffles bring macro-F1 back near the level of matched Random, with a paired interval for the difference that spans zero. Both global iSPLInception controls fall below matched Random and strongly attenuate embedding variation. The drop persists in the control restricted to active positions, which keeps temporal coefficients on reachable offsets. These interventions jointly alter connectivity and activation scale, leaving open how much specific programmed computations contribute to the drop. The localized perturbations leave most of the original advantage intact.

Based on our operational experience, individual Astra invocations typically required 9--13 minutes of reasoning and consumed a substantial fraction of the available five-hour usage quota, occasionally requiring the programming process to be resumed after the quota reset. These observations come from using the service in practice. Given these resource constraints, we evaluate one programmed checkpoint per architecture, enabling a broad investigation across architectural families and downstream recognition tasks.

The downstream experiments and controlled weight perturbations provide complementary evidence of the feasibility of direct representation programming and the functional relevance of the resulting parameter configurations. Downstream repetitions characterize variability in training-window sampling and supervised adaptation conditional on the programmed checkpoints. 

Building upon these findings, future work will investigate the stability of the programming process across independent runs, examining both the emergence of consistent computational structures and the variability of their downstream utility.

\subsection{Trainability Versus Programmability}

The contrasting outcomes of iSPLInception and HART motivate a distinction between neural network trainability and programmability. Architectures designed to facilitate gradient-based optimization are not necessarily equally amenable to direct weight construction. WSP introduces a different requirement: the ability to translate desired computations into numerical parameters while accounting for the interactions among neural layers.

For instance, the multiscale convolutions of iSPLInception and the interaction of attention, normalization and local filtering in HART require different programming strategies. Given the cost of extended-reasoning LLM calls, we prioritized coverage of architectures and datasets and evaluated one programmed checkpoint per architecture. This establishes feasibility but leaves the effects of architecture and programming strategy intertwined. Independent programming runs could assess stability, particularly for contrasting cases such as iSPLInception and HART.

\section{Conclusion}

This work investigated Weight-Space Programming as a mechanism for constructing reusable neural representations of human movement without sensor-data pre-training. Across seven neural architectures and six wearable HAR datasets, our results demonstrate that LLM-generated weights can provide informative frozen representations and advantageous initializations for supervised learning, particularly under limited labeled training data.

We believe that WSP offers opportunities for sensing scenarios in which collecting large pre-training corpora is impractical, but substantial domain knowledge is available. Once constructed, programmed encoders operate independently of the LLM at inference and can undergo conventional supervised adaptation.

Our evaluation assesses reuse across datasets by fitting dataset-specific classifiers and testing them on later recordings or time blocks from the same participant population. Generalization of downstream classifiers to unseen participants remains an open question.

Our investigation adopts a single reference sensing configuration for weight construction. Future work will extend WSP to heterogeneous sensing configurations and modalities. Moreover, although sensor observations are withheld during weight construction, the LLM draws on knowledge acquired during its own pre-training. Future investigations will assess whether complementing this knowledge with a limited number of labeled sensor windows can further improve programmed representations.

\FloatBarrier

\section*{Data availability}
The WSP-HAR release at \url{https://gitlab.di.unimi.it/ewlab/public/wsp-har} provides the analysis code, aggregate results, architecture-design prompt, six original weight-construction prompts, and deterministic constructors and checkpoints for all seven encoders (Appendix~\ref{app:implementation}). The six sensor datasets are available from the providers cited in Section~\ref{sec:experimental-setup} under their respective access conditions. The release includes acquisition instructions and preprocessing code. It omits raw recordings and participant-linked predictions to avoid redistributing individual-level data.

\section*{Funding}
The University of Milan funded access to ChatGPT Edu through its Piano di Sostegno alla Ricerca (PSR 2025, Linea 2). The University's role as funder and OpenAI's role as an access provider were limited to supporting model access. Neither organization was involved in study design, data collection, analysis, interpretation, manuscript preparation, or the decision to submit.

\section*{Declaration of competing interests}
The author declares no competing interests.

\clearpage
\section*{Appendices}
\appendix
\counterwithin{equation}{section}
\counterwithin{figure}{section}
\counterwithin{table}{section}
\section{Weight-Programming Prompts and Constraints}
\label{app:programming}

The weight-construction prompts combined the sensing specification,
the representation objective, and the architecture implementation,
including the identities and dimensions of its trainable tensors.
The agent was instructed to derive the numerical parameters
analytically and explain the computations implemented by the
resulting encoder.

\noindent\textbf{Excerpt from the iSPLInception weight-construction prompt.}

\begin{quote}
\textit{Write the weights from scratch for a human activity recognition
(HAR) encoder that turns a short inertial measurement unit (IMU)
recording into an embedding of human movement. Preserve
complementary motion information that could help a downstream
classifier recognize unknown activities.}

\textit{Set every trainable encoder tensor directly using analytical
reasoning. Briefly explain what the programmed layers compute
and return one constructor that writes the weights using
deterministic formulas. Use the architecture specified below
and deliver the encoder alone.}

\emph{[Excerpt omits intervening instructions.]}

\textit{Exclude all benchmark recordings (including unlabeled windows),
class lists, class labels, data summaries, normalization
statistics, pilot or final scores, pretrained tensors or
activations, teacher outputs, and other models' embeddings.}
\end{quote}

The generated checkpoints were verified for compatibility with
the target architecture, including tensor shapes, numerical
validity, inference on synthetic inputs, and successful
serialization and reloading.

\section{Architecture Specifications and Programmed Computations}
\label{app:architectures}

All encoders map an input of shape $B\times128\times6$ to a
fixed-dimensional embedding per window. The following descriptions
detail the computational paths of the five LLM-designed encoders
and the two established HAR architectures. Within each
architecture, WSP and Random use identical network structures.

\smallskip
\noindent\textbf{MLP.}
The input is divided into eight contiguous 16-sample tiles,
each flattened into 96 components. A shared dense layer with
128 ReLU units processes each tile. Adjacent tile representations
are concatenated in pairs and processed by a shared dense layer
with 32 ReLU units, yielding an ordered 128-dimensional readout.
In parallel, a linear dense layer maps the concatenated
representations of all eight tiles to 96 components.
The two readouts form a 224-dimensional embedding.

\smallskip
\noindent\textbf{TCN.}
Four stride-one, same-padded temporal convolutions use
$(48,64,64,64)$ output channels, kernel sizes $(7,5,5,5)$,
and dilation rates $(1,1,3,9)$.
The first three convolutions use ReLU activations, while
the fourth is linear and feeds a residual connection from
the second convolution, followed by ReLU.
A 16-channel pointwise ReLU projection of the second
convolution is max-pooled over eight 16-sample intervals.
A parallel 40-channel linear projection of the residual
output is average-pooled over four 32-sample intervals.
The two temporally ordered readouts form a
288-dimensional embedding.

\smallskip
\noindent\textbf{GRU.}
A 72-unit reset-after GRU processes the input sequence
using sigmoid gates and a tanh candidate activation.
A shared linear projection maps each hidden state to
24 components. The embedding concatenates the projected
states at zero-based indices 31, 63, and 95, their temporal
mean computed over the entire projected sequence, and
the final unprojected hidden state, yielding 168 components.

\smallskip
\noindent\textbf{CNN--LSTM.}
A same-padded convolution with 48 output channels,
kernel size nine, and ReLU activation is followed by
max pooling with window size and stride four.
A parallel linear convolution with 32 output channels,
kernel size four, and stride four processes the output
of the first convolution.
The resulting representations are concatenated into
32 tokens of width 80 and processed by two independent
64-unit LSTMs in opposite temporal directions.
The intermediate hidden state at traversal index 15
and the terminal cell state of each LSTM are concatenated
into a 256-dimensional embedding.

\smallskip
\noindent\textbf{Transformer.}
The input is divided into 32 four-sample patches,
each projected from 24 to 80 components.
The resulting tokens are processed by a five-head
self-attention layer with 16-dimensional heads and
relative positional biases, followed by a residual
feed-forward block with 120 hidden units and ReLU
activation.
Five learned queries aggregate the tokens through
attention pooling using 32-dimensional keys,
40-dimensional values, and positional biases.
The five readouts form a 200-dimensional embedding.

\smallskip
\noindent\textbf{iSPLInception and HART.}
Both encoders follow the feature-extraction architectures
released by Ek et al.~\cite{ek2025comparing}.
iSPLInception projects eight 16-sample patches to
256-dimensional tokens and processes them through five
Inception modules with convolutional kernels of lengths
68, 34, and 17, together with a pooling branch.
The architecture includes positional embeddings,
batch normalization, and a residual projection.
Global average pooling produces a 256-dimensional embedding.
HART projects the accelerometer and gyroscope signals
separately into 96-dimensional patch representations
and processes them through six blocks combining
sensor-specific attention, liteFormer convolutions,
and feed-forward layers.
Global average pooling produces a 192-dimensional embedding.
All HART conditions incorporate the same correction to
the batch ordering of liteFormer, preserving the original
trainable tensor structure. We loaded the released HART MAE
weights into this corrected architecture without further
pre-training. For all three adaptation protocols, we selected
the earliest HART WSP checkpoint by construction date.

\smallskip
\noindent\textbf{Example of programmed computation.}
To illustrate how signal-processing knowledge is instantiated
in neural parameters, consider the programmed patch projection
of iSPLInception.
For sample $s$ within a 16-sample patch, one column of
the projection kernel contains the coefficients
$\cos(4\pi s/16)/16$ for a single sensor axis.
A second column contains the corresponding negative
coefficients.
At a sampling frequency of 50~Hz, these columns project
the input onto the cosine component at 6.25~Hz.
The pooling branch propagates rectified local maxima
of the two responses separately, and global average
pooling maps each polarity to a distinct embedding
coordinate.
This computation preserves evidence of prominent
frequency-specific responses across patches while
discarding their exact temporal locations.

\section{Dataset Processing and Baseline Configuration}
\label{app:benchmark}

Table~\ref{tab:appendix-dataset-processing} summarizes the
retained sensing configurations, activity vocabularies,
and dataset-specific preprocessing procedures, that are based on the ones proposed in Ek et al~\cite{ek2025comparing}.
Chronological partitions are constructed before windowing,
with adjustments to preserve complete frames in short
recording intervals where possible.

For each dataset, normalization uses a scalar mean and
standard deviation per sensor modality, estimated jointly
over its three axes using only the training partition.
For HHAR, normalization statistics are estimated separately
for each phone model.
Architecture-matched encoders and handcrafted features
receive the same normalized windows.
Sensor foundation models receive the corresponding
physical sensor measurements, aligned to the same
window identities and processed according to their
respective input requirements.

\begin{small}
\begin{longtable}{@{}l p{0.65\linewidth}@{}}
\caption{Retained sensing configurations, activity vocabularies,
and dataset-specific preprocessing.}
\label{tab:appendix-dataset-processing}\\
\toprule
Dataset (participants) & Sensing configuration, activities,
and preprocessing \\
\midrule
\endfirsthead
\toprule
Dataset (participants) & Sensing configuration, activities,
and preprocessing (continued) \\
\midrule
\endhead
\bottomrule
\endfoot

UCI-HAR~\cite{reyesortiz2015hapt} (30) &
Waist-mounted phone. Raw accelerometer and gyroscope
streams sampled at 50~Hz are extracted using the
publisher-provided activity annotations.
The retained activities are walking, upstairs, downstairs,
sitting, standing, and lying.
Chronological splitting is performed within activity
bouts, excluding transitional labels. \\

MotionSense~\cite{malekzadeh2019motionsense} (24) &
Front-pocket iPhone sampled at 50~Hz.
The input comprises user acceleration (g), with gravity
removed by the original data provider, and rotation
rate (rad/s).
Chronological splitting is performed within recordings
of walking, upstairs, downstairs, jogging, sitting,
and standing. \\

HHAR~\cite{stisen2015hhar} (9) &
Phones carried in a tight waist pouch.
Accelerometer and gyroscope measurements are aligned
using device-local creation timestamps, while
chronological splitting uses synchronized arrival
timestamps within each participant and activity.
The retained activities are biking, walking, upstairs,
downstairs, sitting, and standing.
Nexus~4 streams are downsampled by a factor of four,
and Galaxy~S3 and S3~mini streams by a factor of two.
SamsungOld streams are excluded because paired
gyroscope measurements are unavailable. \\

RealWorld~\cite{sztyler2016realworld} (15) &
Waist-mounted accelerometer (m/s$^2$, including gravity)
and gyroscope (rad/s).
Measurements are aligned within each trial through
bounded interpolation on a shared 20~ms grid,
independently within each partition.
The retained activities are upstairs, downstairs,
running, sitting, standing, walking, lying, and jumping. \\

PAMAP2~\cite{reiss2012pamap2} (8) &
Ankle-mounted IMUs from the first eight participants
in the Protocol subset.
The retained activities are lying, sitting, standing,
walking, running, cycling, Nordic walking, upstairs,
downstairs, and rope jumping.
Missing values bounded by valid observations are
interpolated within each partition.
Windows of 256 samples at 100~Hz are downsampled
to 50~Hz using zero-phase filtering. \\

MobiAct v2~\cite{chatzaki2017mobiact} (61) &
Phone carried in a trouser pocket with variable
orientation.
The retained activities are downstairs, upstairs,
jogging, sitting, standing, walking, and jumping.
Chronological splitting uses cumulative recording
time within each participant and activity.
Measurements are interpolated on a 5~ms grid
within each partition and downsampled by a factor
of four, preserving activity-bout boundaries. \\

\end{longtable}
\end{small}

\paragraph{Downstream training.}
The limited-budget training sets are nested within each
downstream seed, ensuring that smaller training sets are
subsets of larger ones.
Architecture-matched conditions share the selected
training windows and initial classification head
parameters.
Fine-tuning experiments reload the original encoder
checkpoint before each fit.
When multiple epochs achieve the highest validation
accuracy, the earliest checkpoint is retained.
In an exploratory sensitivity analysis, we repeated iSPLInception
fine-tuning at ten training windows per class with Adam learning
rates of $2\times10^{-4}$ and $1\times10^{-4}$, keeping the
training cohorts, seeds and model-selection rule fixed.
Relative to $5\times10^{-4}$, both lower rates reduced mean
macro-F1 for each initialization by 2.07--3.17~pp across the six
datasets. Four of the six paired pointwise 95\% intervals
excluded zero. WSP retained the highest mean at each rate.

\paragraph{Random initialization.}
For iSPLInception and HART, we retain the initialization
schemes of their released implementations.
iSPLInception uses LeCun-uniform initialization for its
26 convolutional kernels, Glorot-uniform initialization
and zero bias for the patch projection, and uniform
initialization on $[-0.05,0.05)$ for positional embeddings.
Batch normalization uses the Keras defaults.
HART retains its original layer-specific initialization
schemes, including Glorot-uniform initialization for
liteFormer kernels.

\paragraph{Self-supervised encoders.}
For each target dataset and architecture, we use the
MAE checkpoint released by Ek et al.~\cite{ek2025comparing}
that excludes the corresponding target dataset from
self-supervised pre-training.

\paragraph{Sensor foundation models.}
NormWear~\cite{luo2026normwear} uses the checkpoint
released with version v1.0.0-alpha and its original
wavelet-based input transformation at 50~Hz,
producing a 4,608-dimensional representation.
IMUDINO-85M~\cite{ye2026imudino} uses the released
pre-trained backbone and produces a 768-dimensional
representation.

\section{Supplementary Performance Results}
\label{app:results}

Table~\ref{tab:appendix-frozen-budgets} reports the
architecture-matched differences between WSP and Random
across training budgets, as well as WSP--MAE and Random--MAE
contrasts for iSPLInception and HART.
Tables~\ref{tab:appendix-dataset-effects}
and~\ref{tab:appendix-dataset-mae} provide dataset-level
results at ten labeled training windows per activity,
including the architecture-matched comparisons with MAE.

\begin{table}[pos=H]
\centering\scriptsize
\setlength{\tabcolsep}{4pt}
\caption{Architecture-matched frozen nonlinear-probe macro-F1 contrasts (pp), averaged equally across six datasets and five paired downstream seeds. Each bracketed line gives the paired pointwise 95\% interval for the estimate directly above it. The prespecified primary budget was ten labeled training windows per activity. All uses the complete eligible training partition.}
\label{tab:appendix-frozen-budgets}
\begin{tabular}{@{}llrrrrr@{}}
\toprule
 & & \multicolumn{5}{c}{Labeled training windows per activity} \\
\cmidrule(l){3-7}
Encoder & Contrast & 1 & 10 & 25 & 100 & All \\
\midrule
MLP & WSP--Random & $+10.30$ & $+19.26$ & $+19.12$ & $+17.35$ & $+5.14$ \\
 & & $[7.38, 13.36]$ & $[16.82, 22.15]$ & $[17.97, 20.22]$ & $[16.14, 18.52]$ & $[4.22, 6.13]$ \\
TCN & WSP--Random & $+3.89$ & $+8.59$ & $+6.41$ & $+5.43$ & $+3.60$ \\
 & & $[1.26, 6.11]$ & $[7.19, 9.94]$ & $[4.75, 7.95]$ & $[4.00, 6.83]$ & $[2.89, 4.43]$ \\
GRU & WSP--Random & $+2.49$ & $+7.37$ & $+6.62$ & $+2.97$ & $+2.39$ \\
 & & $[0.72, 4.09]$ & $[6.10, 8.71]$ & $[4.41, 8.96]$ & $[1.98, 4.02]$ & $[1.49, 3.29]$ \\
CNN--LSTM & WSP--Random & $+6.73$ & $+3.49$ & $+4.47$ & $+4.88$ & $+3.91$ \\
 & & $[3.60, 10.34]$ & $[1.65, 5.53]$ & $[2.30, 6.76]$ & $[3.63, 6.17]$ & $[2.89, 4.96]$ \\
Transformer & WSP--Random & $+7.28$ & $+5.05$ & $+5.48$ & $+5.73$ & $+3.27$ \\
 & & $[5.96, 8.98]$ & $[3.31, 6.74]$ & $[4.13, 6.91]$ & $[4.29, 7.35]$ & $[2.27, 4.32]$ \\
iSPLInception & WSP--Random & $+31.16$ & $+26.89$ & $+15.46$ & $+14.85$ & $+11.08$ \\
 & & $[22.57, 37.09]$ & $[18.81, 34.66]$ & $[13.98, 17.04]$ & $[13.04, 16.74]$ & $[9.78, 12.58]$ \\
HART & WSP--Random & $-6.58$ & $-4.12$ & $-4.09$ & $-1.47$ & $+0.79$ \\
 & & $[-8.28, -4.90]$ & $[-6.50, -2.19]$ & $[-5.75, -2.50]$ & $[-2.57, -0.33]$ & $[-0.38, 1.95]$ \\
\midrule
iSPLInception & WSP--MAE & $-0.05$ & $+4.21$ & $+1.94$ & $+1.74$ & $+1.28$ \\
 & & $[-1.71, 1.75]$ & $[2.44, 5.87]$ & $[-0.35, 4.46]$ & $[0.60, 2.83]$ & $[0.25, 2.16]$ \\
iSPLInception & Random--MAE & $-31.20$ & $-22.68$ & $-13.52$ & $-13.12$ & $-9.81$ \\
 & & $[-37.04, -21.90]$ & $[-29.95, -14.97]$ & $[-16.00, -10.84]$ & $[-15.18, -11.19]$ & $[-11.26, -8.57]$ \\
HART & WSP--MAE & $-14.26$ & $-16.60$ & $-14.22$ & $-8.42$ & $-1.59$ \\
 & & $[-16.11, -12.38]$ & $[-18.30, -14.84]$ & $[-15.84, -12.62]$ & $[-9.54, -7.42]$ & $[-2.50, -0.79]$ \\
HART & Random--MAE & $-7.69$ & $-12.48$ & $-10.14$ & $-6.95$ & $-2.38$ \\
 & & $[-9.78, -5.71]$ & $[-15.06, -10.07]$ & $[-12.06, -8.62]$ & $[-8.49, -5.61]$ & $[-3.30, -1.56]$ \\
\bottomrule
\end{tabular}
\end{table}

\begin{table}[pos=H]
\centering\small
\caption{Nonlinear probing performance differences between
WSP and architecture-matched Random encoders at ten labeled
training windows per class. Values are macro-F1 differences
in percentage points, averaged over five downstream seeds.}
\label{tab:appendix-dataset-effects}
\begin{tabular}{@{}lrrrrrrr@{}}
\toprule
Target & MLP & TCN & Transformer & GRU & CNN--LSTM & iSPL & HART \\
\midrule
UCI-HAR/HAPT  & $+9.25$  & $+2.95$  & $+4.74$  & $+5.27$ & $+2.72$ & $+20.19$ & $-3.75$ \\
MotionSense   & $+23.76$ & $+10.61$ & $+3.95$  & $+9.04$ & $+9.04$ & $+33.05$ & $+0.08$ \\
HHAR          & $+18.29$ & $+7.67$  & $+11.20$ & $+4.79$ & $+1.88$ & $+26.07$ & $-5.54$ \\
RealWorld waist & $+20.94$ & $+7.62$ & $+5.26$ & $+7.42$ & $+3.10$ & $+19.67$ & $-3.77$ \\
PAMAP2        & $+14.55$ & $+4.89$  & $+6.63$  & $+8.03$ & $+6.19$ & $+22.65$ & $-6.70$ \\
MobiAct v2    & $+28.76$ & $+17.81$ & $-1.52$  & $+9.68$ & $-1.99$ & $+39.70$ & $-5.03$ \\
\bottomrule
\end{tabular}
\end{table}

\begin{table}[pos=H]
\centering\small
\caption{Architecture-matched comparison of Random, WSP,
and MAE under nonlinear probing at ten labeled training
windows per class. Values are macro-F1 (\%) averaged
over five downstream seeds.}
\label{tab:appendix-dataset-mae}
\begin{tabular}{@{}lrrrrrr@{}}
\toprule
 & \multicolumn{3}{c}{iSPLInception}
 & \multicolumn{3}{c}{HART} \\
\cmidrule(lr){2-4}\cmidrule(lr){5-7}
Target & Random & WSP & MAE & Random & WSP & MAE \\
\midrule
UCI-HAR/HAPT & 52.81 & 72.99 & 72.92 & 66.38 & 62.63 & 76.74 \\
MotionSense  & 43.62 & 76.67 & 67.01 & 57.65 & 57.73 & 70.46 \\
HHAR         & 52.84 & 78.91 & 76.24 & 64.92 & 59.38 & 76.21 \\
RealWorld waist & 53.49 & 73.16 & 70.83 & 56.33 & 52.55 & 72.38 \\
PAMAP2       & 40.08 & 62.74 & 61.45 & 54.97 & 48.27 & 64.21 \\
MobiAct v2   & 23.81 & 63.51 & 54.27 & 44.06 & 39.03 & 59.20 \\
\bottomrule
\end{tabular}
\end{table}

\paragraph{Activity-level recognition errors.}
MotionSense provides an illustrative comparison because
its front-pocket sensing configuration matches the
weight-programming specification.
As shown in Table~\ref{tab:appendix-motionsense-confusion},
the differences between WSP and MAE are activity-dependent.
WSP improves the recognition of walking, upstairs,
downstairs, and standing, whereas MAE achieves higher
recall for sitting and jogging.
The differences therefore reflect distinct patterns of
activity discrimination rather than a uniform improvement
across classes.

\begin{table}[pos=H]
\centering\small
\setlength{\tabcolsep}{3.5pt}
\caption{Row-normalized confusion matrices (\%) for
iSPLInception WSP and MAE on MotionSense under nonlinear
probing at ten labeled training windows per class.
Predictions are pooled across five downstream seeds
evaluated on the same 3,533 test windows.
The support $n$ denotes the number of distinct test
windows per class.
Dn = downstairs, Up = upstairs, Jg = jogging,
Si = sitting, St = standing, Wk = walking.}
\label{tab:appendix-motionsense-confusion}
\begin{tabular}{@{}lrrrrrrrrrrrrr@{}}
\toprule
 & & \multicolumn{6}{c}{WSP}
 & \multicolumn{6}{c}{MAE} \\
\cmidrule(lr){3-8}\cmidrule(lr){9-14}
True class & $n$ & Dn & Up & Jg & Si & St & Wk
                 & Dn & Up & Jg & Si & St & Wk \\
\midrule
Downstairs & 235 & \textbf{59.1} & 15.1 & 8.4 & 0.0 & 0.0 & 17.4 & \textbf{47.1} & 22.8 & 4.9 & 0.0 & 1.0 & 24.3 \\
Upstairs   & 314 & 5.4 & \textbf{86.1} & 0.3 & 0.0 & 0.1 & 8.2 & 6.2 & \textbf{71.8} & 0.5 & 2.4 & 0.8 & 18.3 \\
Jogging    & 302 & 3.6 & 0.1 & \textbf{89.3} & 0.0 & 0.0 & 7.0 & 5.1 & 1.0 & \textbf{91.7} & 0.0 & 0.0 & 2.2 \\
Sitting    & 939 & 0.2 & 0.7 & 0.0 & \textbf{67.8} & 31.2 & 0.0 & 0.0 & 0.2 & 0.0 & \textbf{92.2} & 7.5 & 0.1 \\
Standing   & 839 & 0.5 & 0.9 & 0.0 & 16.0 & \textbf{82.3} & 0.3 & 0.0 & 0.3 & 0.0 & 56.4 & \textbf{43.3} & 0.0 \\
Walking    & 904 & 6.0 & 5.9 & 2.2 & 0.0 & 0.0 & \textbf{86.0} & 17.0 & 11.2 & 3.0 & 1.0 & 0.0 & \textbf{67.8} \\
\bottomrule
\end{tabular}
\end{table}

\FloatBarrier
\section{Statistical Analysis}
\label{app:statistics}

Recognition performance is measured using macro-F1,
computed over the fixed activity vocabulary of each
dataset.
For activity $c$, the F1 score is defined as

\begin{equation}
F_{1,c} =
\frac{2\mathrm{TP}_c}{N_c+\widehat{N}_c},
\end{equation}

where $\mathrm{TP}_c$ denotes the number of true positives,
and $N_c$ and $\widehat{N}_c$ denote the numbers of true
and predicted instances of activity $c$, respectively.
Macro-F1 is computed from the pooled test predictions
of each downstream fit and subsequently averaged
over the five downstream seeds.
Aggregated results assign equal weight to each
included dataset and training budget.

Table~\ref{tab:appendix-frozen-budgets} reports the nonlinear
probe contrasts at ten labeled training windows per class
and the four other training budgets.
Uncertainty is characterized using approximate
95\% percentile confidence intervals obtained from
10,000 valid paired bootstrap replicates.

Within each dataset, test participants are sampled
with replacement, retaining all test windows associated
with each sampled participant.
This preserves dependencies among observations from
the same individual, including overlapping windows.
Participant samples are shared across compared
conditions and training budgets.
Replicates omitting any activity in the target
vocabulary are discarded and resampled.

To additionally account for downstream training
variability, the five matched downstream seeds are
sampled with replacement, using the same seed
multiplicities across conditions and datasets.
For each replicate, macro-F1 is recomputed from
the resampled participant-level confusion counts
for each selected seed.
Paired performance differences are then averaged
over the sampled seeds and, where applicable,
over datasets and training budgets.

The resulting intervals characterize uncertainty
conditional on the evaluated programmed checkpoints.
They account for participant-level test variability
and downstream training variability, but not for
variability across independent weight-programming
interactions.
The intervals are pointwise and are not adjusted
for multiple comparisons.
Consequently, comparisons across architectures and
training budgets are interpreted descriptively.

\section{Additional Embedding Analyses}
\label{app:embeddings}

Embedding diagnostics use up to 4,096 training windows
and 2,048 test windows per dataset, sampled without
replacement and shared across compared encoders.
The complete partition is used when its size is
below the corresponding threshold.

Cross-subject Precision@10 is computed in the original
embedding space using Euclidean distance.
Reference windows from the same participant as the
query are excluded.
Queries are retained when at least ten eligible
reference windows are available, including at least
one instance of the query activity.
Paired confidence intervals for retrieval performance
are obtained by resampling test participants while
keeping the training reference bank and evaluated
checkpoints fixed.

Table~\ref{tab:appendix-retrieval} reports the
architecture-matched embedding diagnostics for the UCI-HAR dataset. As it is possible to observe, the UMAP projections of the iSPLInception WSP and SSL-MAE embeddings show a similar overall activity structure, with comparable patterns of separation and overlap across activities.

\begin{table}[pos=H]
\centering\small
\caption{Architecture-matched embedding diagnostics.
Precision@10 differences are WSP minus comparator,
in percentage points.
Results assign equal weight to the six datasets.
Random results are averaged over five initializations.}
\label{tab:appendix-retrieval}
\begin{tabular}{@{}llrrr@{}}
\toprule
Architecture & Comparator & Precision@10 difference
& Targets favoring WSP & Effective rank \\
 & & (pp) & (of six) & (WSP / comparator) \\
\midrule
MLP           & Random & $+17.48$ & 6 & $109.7 / 159.1$ \\
TCN           & Random & $-0.51$  & 3 & $80.1 / 120.1$ \\
Transformer   & Random & $+7.69$  & 6 & $68.9 / 42.2$ \\
GRU           & Random & $-0.66$  & 4 & $67.5 / 52.0$ \\
CNN--LSTM     & Random & $+5.62$  & 5 & $41.5 / 118.1$ \\
iSPLInception & Random & $+13.03$ & 6 & $56.1 / 63.0$ \\
iSPLInception & MAE    & $+4.41$  & 5 & $56.1 / 73.3$ \\
HART          & Random & $+0.61$  & 3 & $46.4 / 60.0$ \\
HART          & MAE    & $-8.74$  & 0 & $46.4 / 94.4$ \\
\bottomrule
\end{tabular}
\end{table}

\begin{figure}[pos=!htbp]
\centering
\includegraphics[width=.65\linewidth]{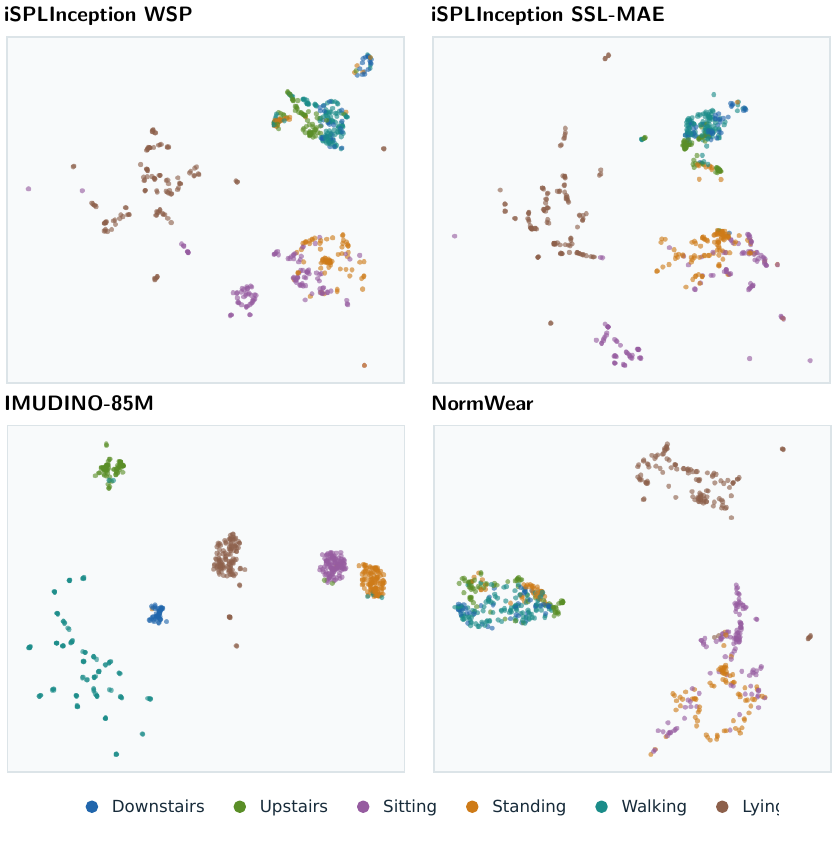}
\caption{Frozen representations of the same 607 UCI-HAR/HAPT test windows, colored by activity. For each encoder, UMAP was fitted independently on the embeddings of the same 4,096 training windows without activity labels and then applied to the held-out windows. Coordinates are specific to each panel.}
\label{fig:uci-har-umap}
\end{figure}

\FloatBarrier
\section{Implementation and Reproducibility}
\label{app:implementation}

The downstream implementation extends the experimental
framework released by Ek et al.~\cite{ek2025comparing}.
Neural network experiments were conducted using
TensorFlow 2.15.1 and Keras 2.15.0 on an NVIDIA A100
GPU with Multi-Instance GPU (MIG) enabled.

The programmed checkpoints are constructed using
deterministic Python scripts, allowing their numerical
parameters to be regenerated without further LLM
interactions.
The repository provides the original architecture-design
prompt and six original weight-construction prompts.
The exact GRU weight-construction prompt could not be recovered.
Architecture implementations, deterministic constructors
and evaluated checkpoints are available for all seven encoders,
along with data partitioning, downstream training and
statistical analysis code.
Software dependencies and checkpoint versions are
documented separately in the accompanying repository.

\FloatBarrier

\section*{Declaration of generative AI and AI-assisted technologies in the manuscript preparation process}
The author used ChatGPT and Codex (OpenAI), including GPT-6.2 Sol with high reasoning, to assist with implementation, literature searches, reference checks, manuscript organization, drafting, language editing, and comparison of the manuscript with experimental records. The review used the scientific-writing and scientific-critical-thinking skills~\cite{kassis2026scientificagentskills}. ChatGPT (\texttt{gpt-image}) also generated Figure~\ref{fig:wsp-workflow}. The author reviewed and edited the content and takes full responsibility for the article.

\section*{Acknowledgments}
The author acknowledges OpenAI for providing additional
model access through the ChatGPT for Academic Researchers
program.

\bibliographystyle{elsarticle-num}
\bibliography{references}

@article{ek2025comparing,
  author = {Ek, Sannara and Presotto, Riccardo
            and Civitarese, Gabriele
            and Portet, Fran{\c{c}}ois
            and Lalanda, Philippe and Bettini, Claudio},
  title = {Comparing Self-Supervised Learning Techniques
           for Wearable Human Activity Recognition},
  journal = {CCF Transactions on Pervasive Computing
             and Interaction},
  volume = {7},
  number = {3},
  pages = {324--341},
  year = {2025},
  publisher = {Springer},
  doi = {10.1007/s42486-024-00182-9}
}

@misc{reyesortiz2015hapt,
  author       = {Reyes-Ortiz, Jorge and Anguita, Davide
                  and Oneto, Luca and Parra, Xavier},
  title        = {Smartphone-Based Recognition of Human Activities and Postural Transitions},
  howpublished = {UCI Machine Learning Repository, dataset},
  year         = {2015},
  doi          = {10.24432/C54G7M}
}

@inproceedings{malekzadeh2019motionsense,
  author    = {Malekzadeh, Mohammad and Clegg, Richard G.
               and Cavallaro, Andrea and Haddadi, Hamed},
  title     = {Mobile Sensor Data Anonymization},
  booktitle = {Proceedings of the International Conference on Internet of Things Design and Implementation},
  publisher = {ACM},
  address   = {New York, NY, USA},
  pages     = {49--58},
  year      = {2019},
  doi       = {10.1145/3302505.3310068}
}

@inproceedings{stisen2015hhar,
  author    = {Stisen, Allan and Blunck, Henrik and Bhattacharya, Sourav
               and Prentow, Thor Siiger and Kj{\ae}rgaard, Mikkel Baun
               and Dey, Anind and Sonne, Tobias and Jensen, Mads M{\o}ller},
  title     = {Smart Devices Are Different: Assessing and Mitigating Mobile Sensing Heterogeneities for Activity Recognition},
  booktitle = {Proceedings of the 13th ACM Conference on Embedded Networked Sensor Systems},
  publisher = {ACM},
  address   = {New York, NY, USA},
  pages     = {127--140},
  year      = {2015},
  doi       = {10.1145/2809695.2809718}
}

@inproceedings{sztyler2016realworld,
  author    = {Sztyler, Timo and Stuckenschmidt, Heiner},
  title     = {On-Body Localization of Wearable Devices: An Investigation of Position-Aware Activity Recognition},
  booktitle = {2016 IEEE International Conference on Pervasive Computing and Communications (PerCom)},
  publisher = {IEEE},
  address   = {Sydney, Australia},
  pages     = {1--9},
  year      = {2016},
  doi       = {10.1109/PERCOM.2016.7456521}
}

@inproceedings{reiss2012pamap2,
  author    = {Reiss, Attila and Stricker, Didier},
  title     = {Introducing a New Benchmarked Dataset for Activity Monitoring},
  booktitle = {2012 16th International Symposium on Wearable Computers},
  publisher = {IEEE},
  address   = {Newcastle, United Kingdom},
  pages     = {108--109},
  year      = {2012},
  doi       = {10.1109/ISWC.2012.13}
}

@inproceedings{chatzaki2017mobiact,
  author    = {Chatzaki, Charikleia and Pediaditis, Matthew
               and Vavoulas, George and Tsiknakis, Manolis},
  title     = {Human Daily Activity and Fall Recognition Using a Smartphone's Acceleration Sensor},
  booktitle = {Information and Communication Technologies for Ageing Well and e-Health},
  series    = {Communications in Computer and Information Science},
  volume    = {736},
  publisher = {Springer},
  address   = {Cham},
  pages     = {100--118},
  year      = {2017},
  doi       = {10.1007/978-3-319-62704-5_7}
}

@inproceedings{haresamudram2019features,
  author    = {Haresamudram, Harish and Anderson, David V.
               and Pl{\"o}tz, Thomas},
  title     = {On the Role of Features in Human
               Activity Recognition},
  booktitle = {Proceedings of the 23rd International
               Symposium on Wearable Computers},
  pages     = {78--88},
  year      = {2019},
  doi       = {10.1145/3341163.3347727}
}

@article{wang2019deep,
  author  = {Wang, Jindong and Chen, Yiqiang and Hao, Shuji
             and Peng, Xiaohui and Hu, Lisha},
  title   = {Deep Learning for Sensor-Based Activity
             Recognition: A Survey},
  journal = {Pattern Recognition Letters},
  volume  = {119},
  pages   = {3--11},
  year    = {2019},
  doi     = {10.1016/j.patrec.2018.02.010}
}

@article{zhang2022deep,
  author  = {Zhang, Shibo and Li, Yaxuan and Zhang, Shen
             and Shahabi, Farzad and Xia, Stephen
             and Deng, Yu and Alshurafa, Nabil},
  title   = {Deep Learning in Human Activity Recognition
             with Wearable Sensors: A Review on Advances},
  journal = {Sensors},
  volume  = {22},
  number  = {4},
  pages   = {1476},
  year    = {2022},
  doi     = {10.3390/s22041476}
}

@article{ordonez2016deep,
  author  = {Ord{\'o}{\~n}ez, Francisco Javier
             and Roggen, Daniel},
  title   = {Deep Convolutional and {LSTM} Recurrent
             Neural Networks for Multimodal Wearable
             Activity Recognition},
  journal = {Sensors},
  volume  = {16},
  number  = {1},
  pages   = {115},
  year    = {2016},
  doi     = {10.3390/s16010115}
}

@article{ispInception,
  author  = {Ronald, Mutegeki and Poulose, Alwin
             and Han, Dong Seog},
  title   = {{iSPLInception}: An Inception-ResNet Deep
             Learning Architecture for Human Activity
             Recognition},
  journal = {IEEE Access},
  volume  = {9},
  pages   = {68985--69001},
  year    = {2021},
  doi     = {10.1109/ACCESS.2021.3078184}
}

@article{hart2023,
  author = {Ek, Sannara and Portet, Fran{\c{c}}ois
            and Lalanda, Philippe},
  title = {Transformer-based Models to Deal with
           Heterogeneous Environments in Human
           Activity Recognition},
  journal = {Personal and Ubiquitous Computing},
  volume = {27},
  pages = {2267--2280},
  year = {2023},
  publisher = {Springer},
  doi = {10.1007/s00779-023-01776-3}
}

@article{saeed2019multitask,
  author    = {Saeed, Aaqib and {\"O}z{\c{c}}elebi, Tanir
               and Lukkien, Johan},
  title     = {Multi-Task Self-Supervised Learning
               for Human Activity Detection},
  journal   = {Proceedings of the ACM on Interactive,
               Mobile, Wearable and Ubiquitous Technologies},
  volume    = {3},
  number    = {2},
  articleno = {61},
  year      = {2019},
  doi       = {10.1145/3328932}
}

@inproceedings{haresamudram2020masked,
  author    = {Haresamudram, Harish and Beedu, Apoorva
               and Agrawal, Varun and Grady, Patrick L.
               and Essa, Irfan and Hoffman, Judy
               and Pl{\"o}tz, Thomas},
  title     = {Masked Reconstruction Based Self-Supervision
               for Human Activity Recognition},
  booktitle = {Proceedings of the 2020 International
               Symposium on Wearable Computers},
  pages     = {45--49},
  year      = {2020},
  doi       = {10.1145/3410531.3414306}
}

@misc{tang2020exploring,
  author        = {Tang, Chi Ian and Perez-Pozuelo, Ignacio
                   and Spathis, Dimitris and Mascolo, Cecilia},
  title         = {Exploring Contrastive Learning in Human
                   Activity Recognition for Healthcare},
  year          = {2020},
  eprint        = {2011.11542},
  archivePrefix = {arXiv},
  url           = {https://arxiv.org/abs/2011.11542}
}

@article{maskcae2024,
  author  = {Cheng, Dongzhou and Zhang, Lei and Qin, Lutong
             and Wang, Shuoyuan and Wu, Hao and Song, Aiguo},
  title   = {{MaskCAE}: Masked Convolutional AutoEncoder
             via Sensor Data Reconstruction for
             Self-Supervised Human Activity Recognition},
  journal = {IEEE Journal of Biomedical and Health Informatics},
  volume  = {28},
  number  = {5},
  pages   = {2687--2698},
  year    = {2024},
  doi     = {10.1109/JBHI.2024.3373019}
}

@article{haresamudram2024discrete,
  author  = {Haresamudram, Harish and Essa, Irfan
             and Pl{\"o}tz, Thomas},
  title   = {Towards Learning Discrete Representations
             via Self-Supervision for Wearables-Based
             Human Activity Recognition},
  journal = {Sensors},
  volume  = {24},
  number  = {4},
  pages   = {1238},
  year    = {2024},
  doi     = {10.3390/s24041238}
}

@inproceedings{dhekane2023much,
  author    = {Dhekane, Sourish Gunesh and Haresamudram, Harish
               and Thukral, Megha and Pl{\"o}tz, Thomas},
  title     = {How Much Unlabeled Data Is Really Needed
               for Effective Self-Supervised Human
               Activity Recognition?},
  booktitle = {Proceedings of the 2023 ACM International
               Symposium on Wearable Computers},
  pages     = {66--70},
  year      = {2023},
  doi       = {10.1145/3594738.3611366}
}

@article{haresamudram2025past,
  author    = {Haresamudram, Harish and Tang, Chi Ian
               and Suh, Sungho and Lukowicz, Paul
               and Pl{\"o}tz, Thomas},
  title     = {Past, Present, and Future of Sensor-Based
               Human Activity Recognition Using Wearables:
               A Surveying Tutorial on a Still
               Challenging Task},
  journal   = {Proceedings of the ACM on Interactive,
               Mobile, Wearable and Ubiquitous Technologies},
  volume    = {9},
  number    = {2},
  articleno = {34},
  pages     = {1--44},
  year      = {2025},
  doi       = {10.1145/3729467}
}

@article{bulling2014tutorial,
  author    = {Bulling, Andreas and Blanke, Ulf and Schiele, Bernt},
  title     = {A Tutorial on Human Activity Recognition Using
               Body-Worn Inertial Sensors},
  journal   = {ACM Computing Surveys},
  volume    = {46},
  number    = {3},
  articleno = {33},
  pages     = {1--33},
  year      = {2014},
  doi       = {10.1145/2499621}
}

@article{haresamudram2021cpc,
  author    = {Haresamudram, Harish and Essa, Irfan
               and Pl{\"o}tz, Thomas},
  title     = {Contrastive Predictive Coding for Human
               Activity Recognition},
  journal   = {Proceedings of the ACM on Interactive,
               Mobile, Wearable and Ubiquitous Technologies},
  volume    = {5},
  number    = {2},
  articleno = {65},
  pages     = {1--26},
  year      = {2021},
  doi       = {10.1145/3463506}
}

@article{haresamudram2022assessing,
  author    = {Haresamudram, Harish and Essa, Irfan
               and Pl{\"o}tz, Thomas},
  title     = {Assessing the State of Self-Supervised
               Human Activity Recognition Using Wearables},
  journal   = {Proceedings of the ACM on Interactive,
               Mobile, Wearable and Ubiquitous Technologies},
  volume    = {6},
  number    = {3},
  articleno = {116},
  pages     = {1--47},
  year      = {2022},
  doi       = {10.1145/3550299}
}

@article{yuan2024ssl,
  author  = {Yuan, Hang and Chan, Shing
             and Creagh, Andrew P. and Tong, Catherine
             and Acquah, Aidan and Clifton, David A.
             and Doherty, Aiden},
  title   = {Self-Supervised Learning for Human Activity
             Recognition Using 700,000 Person-Days
             of Wearable Data},
  journal = {npj Digital Medicine},
  volume  = {7},
  number  = {1},
  pages   = {91},
  year    = {2024},
  doi     = {10.1038/s41746-024-01062-3}
}

@article{luo2026normwear,
  author = {Luo, Yunfei and Chen, Yuliang
            and Salekin, Asif and Rahman, Tauhidur},
  title = {Toward Foundation Model for Multivariate
           Wearable Sensing of Physiological Signals},
  journal = {ACM Transactions on Computing for Healthcare},
  volume = {7},
  number = {3},
  numpages = {43},
  year = {2026},
  publisher = {ACM},
  doi = {10.1145/3803808}
}

@misc{ye2026imudino,
  author        = {Ye, Zhoutong and Zhang, Chengwen
                   and Wang, Zixuan and Jian, Xufeng
                   and He, Zhe and Wan, Qingyang
                   and Wang, Xutong and Liu, Jiaqi
                   and Sun, Mingze and Mei, Yu
                   and Yu, Chun and Shi, Yuanchun},
  title         = {{IMUDINO}: Self-Distilled Foundation
                   Model for Inertial Sensing},
  year          = {2026},
  eprint        = {2611.07437},
  archivePrefix = {arXiv},
  primaryClass  = {cs.LG}
}

@article{bruna2013invariant,
  author  = {Bruna, Joan and Mallat, St{\'e}phane},
  title   = {Invariant Scattering Convolution Networks},
  journal = {IEEE Transactions on Pattern Analysis
             and Machine Intelligence},
  volume  = {35},
  number  = {8},
  pages   = {1872--1886},
  year    = {2013},
  doi     = {10.1109/TPAMI.2012.230}
}

@inproceedings{lindner2023tracr,
  author    = {Lindner, David and Kram{\'a}r, J{\'a}nos
               and Farquhar, Sebastian and Rahtz, Matthew
               and McGrath, Thomas and Mikulik, Vladimir},
  title     = {{Tracr}: Compiled Transformers as a
               Laboratory for Interpretability},
  booktitle = {Advances in Neural Information
               Processing Systems},
  volume    = {36},
  pages     = {37876--37899},
  year      = {2023},
  doi       = {10.52202/075280-1649},
  url       = {https://proceedings.neurips.cc/paper_files/paper/2023/hash/771155abaae744e08576f1f3b4b7ac0d-Abstract-Conference.html}
}

@inproceedings{li2025sensorllm,
  author    = {Li, Zechen and Deldari, Shohreh
               and Chen, Linyao and Xue, Hao
               and Salim, Flora D.},
  title     = {{SensorLLM}: Aligning Large Language Models
               with Motion Sensors for Human Activity
               Recognition},
  booktitle = {Proceedings of the 2025 Conference on
               Empirical Methods in Natural Language
               Processing},
  pages     = {354--379},
  publisher = {Association for Computational Linguistics},
  year      = {2025},
  doi       = {10.18653/v1/2025.emnlp-main.19},
  url       = {https://aclanthology.org/2025.emnlp-main.19/}
}

@article{yan2025lanhar,
  author    = {Yan, Hua and Tan, Heng and Ding, Yi
               and Zhou, Pengfei and Namboodiri, Vinod
               and Yang, Yu},
  title     = {Large Language Model-Guided Semantic
               Alignment for Human Activity Recognition},
  journal   = {Proceedings of the ACM on Interactive,
               Mobile, Wearable and Ubiquitous Technologies},
  volume    = {9},
  number    = {4},
  articleno = {230},
  pages     = {1--25},
  year      = {2025},
  doi       = {10.1145/3770652}
}

@inproceedings{zhang2025sensorlm,
  author = {Zhang, Yuwei and Ayush, Kumar
            and Qiao, Siyuan and Heydari, A. Ali
            and Narayanswamy, Girish
            and Xu, Maxwell A.
            and Metwally, Ahmed A.
            and Xu, Shawn and Garrison, Jake
            and Xu, Xuhai and Althoff, Tim
            and Liu, Yun and Kohli, Pushmeet
            and Zhan, Jiening and Malhotra, Mark
            and Patel, Shwetak and Mascolo, Cecilia
            and Liu, Xin and McDuff, Daniel
            and Yang, Yuzhe},
  title = {{SensorLM}: Learning the Language of
           Wearable Sensors},
  booktitle = {Advances in Neural Information
               Processing Systems},
  volume = {38},
  pages = {52274--52310},
  year = {2025},
  doi = {10.52202/085713-1559},
  url = {https://proceedings.neurips.cc/paper_files/paper/2025/hash/42cd98f0e7520d4a63c34891ac1c972f-Abstract-Conference.html}
}

@misc{takehi2026sparks,
  author       = {Takehi, Rikiya and Teoh, Jayden
                  and Zhang, Alex and Khattab, Omar},
  title        = {Sparks of Weight-Space Programming:
                  {LLMs} Can Natively Read \& Write
                  Neural Network Weights},
  year         = {2026},
  month        = nov,
  howpublished = {Research article},
  url          = {https://rikiyat.github.io/blog/weight-space-programming/},
  note         = {Published November 2, 2026}
}

@misc{goworek2026replicating,
  author        = {Goworek, Roksana and Hickey, Alexander
                   and Nanni, Federico
                   and O'Reilly, Martin},
  title         = {Replicating and Extending Weight-Space
                   Programming: Frontier {LLMs} Compile
                   Programs into Weights and Read
                   Input Layers},
  year          = {2026},
  eprint        = {2611.21449},
  archivePrefix = {arXiv},
  url           = {https://arxiv.org/abs/2611.21449}
}

@misc{moreira2026openwsp,
  author        = {Moreira, Pedro
                   and Lumburovska, Leonida},
  title         = {How Much Weight Can Your {LLM} Bench?
                   Benchmarking Weight-Space Programming
                   on Open Language Models},
  year          = {2026},
  eprint        = {2611.36676},
  archivePrefix = {arXiv},
  url           = {https://arxiv.org/abs/2611.36676}
}

@misc{ok2026wsp,
  author        = {Ok, Hyunjong and Lee, Jaeho},
  title         = {Weight-Space Programming Doesn't
                   Need Transformers},
  year          = {2026},
  eprint        = {2611.22055},
  archivePrefix = {arXiv},
  url           = {https://arxiv.org/abs/2611.22055}
}

@misc{mehta2026interpretable,
  author        = {Mehta, Yash and Singh, Chandan
                   and Xu, Weijia and Antonello, Richard J.
                   and Flinker, Adeen and Mesgarani, Nima
                   and Bonner, Michael F.
                   and Jojic, Nebojsa and Gao, Jianfeng},
  title         = {Interpretable Weight-Space Programming
                   Builds Transparent Transformers
                   and Brain Encoding Models},
  year          = {2026},
  eprint        = {2611.18114},
  archivePrefix = {arXiv},
  url           = {https://arxiv.org/abs/2611.18114}
}

@article{bian2026foundation,
  author = {Bian, Sizhen and Liu, Mengxi
            and Ray, Lala Shakti Swarup and Zhou, Bo
            and Guo, Bin and Yu, Zhiwen
            and Pl{\"o}tz, Thomas and Lukowicz, Paul
            and Yuan, Siyu and Rey, Vitor Fortes},
  title = {Foundation Models Defining a New Era in
           Sensor-based Human Activity Recognition:
           A Survey and Outlook},
  journal = {Proceedings of the ACM on Interactive,
             Mobile, Wearable and Ubiquitous Technologies},
  volume = {10},
  number = {2},
  articleno = {31},
  numpages = {38},
  year = {2026},
  month = jun,
  publisher = {ACM},
  doi = {10.1145/3810230}
}

@inproceedings{ji2024hargpt,
  author    = {Ji, Sijie and Zheng, Xinzhe and Wu, Chenshu},
  title     = {{HARGPT}: Are {LLMs} Zero-Shot Human
               Activity Recognizers?},
  booktitle = {2024 IEEE International Workshop on
               Foundation Models for Cyber-Physical
               Systems and Internet of Things (FMSys)},
  pages     = {38--43},
  year      = {2024},
  doi       = {10.1109/FMSys62467.2024.00011}
}

@article{civitarese2025zeroshot,
  author    = {Civitarese, Gabriele and Fiori, Michele
               and Choudhary, Priyankar and Bettini, Claudio},
  title     = {Large Language Models Are Zero-Shot
               Recognizers for Activities of Daily Living},
  journal   = {ACM Transactions on Intelligent Systems
               and Technology},
  volume    = {16},
  number    = {4},
  articleno = {78},
  pages     = {1--32},
  year      = {2025},
  doi       = {10.1145/3725856}
}

@inproceedings{arrotta2024contextgpt,
  author    = {Arrotta, Luca and Bettini, Claudio
               and Civitarese, Gabriele and Fiori, Michele},
  title     = {{ContextGPT}: Infusing {LLMs} Knowledge
               into Neuro-Symbolic Activity Recognition
               Models},
  booktitle = {2024 IEEE International Conference on
               Smart Computing (SMARTCOMP)},
  pages     = {55--62},
  year      = {2024},
  doi       = {10.1109/SMARTCOMP61445.2024.00029}
}

@inproceedings{moon2023imu2clip,
  author    = {Moon, Seungwhan and Madotto, Andrea
               and Lin, Zhaojiang and Saraf, Aparajita
               and Bearman, Amy and Damavandi, Babak},
  title     = {{IMU2CLIP}: Language-Grounded Motion
               Sensor Translation with Multimodal
               Contrastive Learning},
  booktitle = {Findings of the Association for
               Computational Linguistics: EMNLP 2023},
  pages     = {13246--13253},
  year      = {2023},
  doi       = {10.18653/v1/2023.findings-emnlp.883}
}

@inproceedings{hong2025llm4har,
  author    = {Hong, Zhiqing and Song, Yiwei and Li, Zelong
               and Yu, Anlan and Zhong, Shuxin
               and Ding, Yi and He, Tian and Zhang, Desheng},
  title     = {{LLM4HAR}: Generalizable On-device Human
               Activity Recognition with Pretrained {LLMs}},
  booktitle = {Proceedings of the 31st ACM SIGKDD
               Conference on Knowledge Discovery
               and Data Mining},
  pages     = {4511--4521},
  year      = {2025},
  doi       = {10.1145/3711896.3737226}
}

@misc{li2026weightcode,
  author        = {Li, Bo and Cui, Taoyong and Zhang, Bob
                   and Li, Mengran and Zhang, Chengyang
                   and Zhang, Yang and Heng, Pheng Ann
                   and Ouyang, Wanli and Li, Pengfei and Zhang, Luxia
                   and Yin, Zhenfei and Wu, Yingcheng and Yang, Ling},
  title         = {{WeightCode}: Installing New Capabilities
                   into Neural Networks via Weight-Space
                   Programming},
  year          = {2026},
  eprint        = {2611.25476v2},
  archivePrefix = {arXiv},
  url           = {https://arxiv.org/abs/2611.25476v2}
}

@misc{marasini2026weightbench,
  author        = {Marasini, Aayush and Khadka, Barsat
                   and Rahimi, Nick},
  title         = {{WeightBench}: Evaluating Language Models
                   as Weight-Space Programmers},
  year          = {2026},
  eprint        = {2611.18553},
  archivePrefix = {arXiv},
  url           = {https://arxiv.org/abs/2611.18553}
}

@misc{zenkner2026coretab,
  author        = {Zenkner, Janis and Bartelt, Christian
                   and Herre, Markus and Birsan, Mihail},
  title         = {Neural Engineering with Weight-Space
                   Programming: Efficient Tabular
                   Predictors Built by {LLMs}},
  year          = {2026},
  eprint        = {2612.01168},
  archivePrefix = {arXiv},
  primaryClass  = {cs.LG},
  url           = {https://arxiv.org/abs/2612.01168}
}

@misc{lindholz2026medical,
  author = {Lindholz, Maximilian
            and Ruppel, Richard
            and Milnik, Annette
            and Halskov, Sebastian
            and Eminovic, Semil
            and Hamm, Charlie A.
            and Schmidt, Robin
            and Knupfer, Anika
            and Hutter, Jana
            and M{\"u}ller, Johanna P.
            and Dominguez Aleixo, Carolina
            and Nawabi, Jawed
            and Vogel-Claussen, Jens
            and Penzkofer, Tobias},
  title = {Weight-Space Programming for Medical Imaging:
           Do We Still Need Training Data?},
  year = {2026},
  eprint = {2611.12066},
  archivePrefix = {arXiv},
  primaryClass = {cs.CV},
  url = {https://arxiv.org/abs/2611.12066}
}

@inproceedings{anguita2013public,
  author    = {Davide Anguita and Alessandro Ghio and Luca Oneto and Xavier Parra and Jorge L. Reyes-Ortiz},
  title     = {A Public Domain Dataset for Human Activity Recognition Using Smartphones},
  booktitle = {Proceedings of the European Symposium on Artificial Neural Networks, Computational Intelligence and Machine Learning (ESANN)},
  pages     = {437--442},
  year      = {2013},
  url       = {https://www.esann.org/sites/default/files/proceedings/legacy/es2013-84.pdf}
}

@misc{varam2026mixedsignals,
  author        = {Varam, Dara and Aminosharieh Najafi, Taraneh and Atienza, David},
  title         = {Mixed Signals: Weight-Space Programming for {EEG} and {ECG}},
  year          = {2026},
  eprint        = {2611.13758},
  archivePrefix = {arXiv},
  url           = {https://arxiv.org/abs/2611.13758}
}

@article{feng2026sensorlayouts,
  author    = {Feng, Mingfei and Zhang, Qiwei and Fang, Hongbin},
  title     = {A comprehensive {IMU} dataset for evaluating sensor layouts in human activity and intensity recognition},
  journal   = {Scientific Data},
  year      = {2026},
  volume    = {13},
  number    = {1},
  articleno = {317},
  numpages  = {12},
  doi       = {10.1038/s41597-026-06710-9}
}

@misc{yao2026featureanchors,
  author        = {Yao, Ruijie and Li, Chenhang and Zhuo, Danyang and Chen, Tingjun and Ni, Xiaoyue},
  title         = {Feature Anchors for Time-Series Sensor-Based Human Activity Recognition},
  year          = {2026},
  eprint        = {2604.25092},
  archivePrefix = {arXiv},
  primaryClass  = {cs.HC},
  doi           = {10.48550/arXiv.2604.25092},
  note          = {Preprint}
}

@article{enokibori2024rtsfnet,
  author    = {Enokibori, Yu},
  title     = {{rTsfNet}: A {DNN} Model with Multi-head {3D} Rotation and Time Series Feature Extraction for {IMU}-based Human Activity Recognition},
  journal   = {Proceedings of the ACM on Interactive, Mobile, Wearable and Ubiquitous Technologies},
  year      = {2024},
  volume    = {8},
  number    = {4},
  articleno = {202},
  numpages  = {26},
  doi       = {10.1145/3699733}
}

@misc{kassis2026scientificagentskills,
  author        = {Kassis, Timothy and Agarwal, Vinayak and He, Yuhuan and Patel, Darshil and Brueckner, Aubrey M.},
  title         = {Scientific Agent Skills: A Library of Procedural Knowledge for Research Agents},
  year          = {2026},
  eprint        = {2609.00065},
  archivePrefix = {arXiv},
  primaryClass  = {cs.CL},
  doi           = {10.48550/arXiv.2609.00065},
  url           = {https://arxiv.org/abs/2609.00065},
  note          = {Preprint}
}
\end{document}